\pdfoutput=1
\documentclass[letterpaper]{article} 
\usepackage[preprint]{aaai2027}  
\usepackage[hyphens]{url}  
\usepackage{graphicx} 
\usepackage{natbib}  
\usepackage{caption} 
\usepackage{booktabs}
\usepackage{amsmath,amssymb,amsthm}

\newtheorem{proposition}{Proposition}

\title{PUG: Prior-Guided Anisotropy for Expressive 3D Gaussian Human Avatars}
\author{
    Zhaoxin Shi\textsuperscript{\rm 1},
    Shutong Zhou\textsuperscript{\rm 1},
    Zhongyi Zhang\textsuperscript{\rm 1},
    Yanpu Yu\textsuperscript{\rm 1},
    Tianyi Wei\textsuperscript{\rm 2}\corresponding,
    Weiming Zhang\textsuperscript{\rm 1}\corresponding
}
\affiliations{
    \textsuperscript{\rm 1}Anhui Provincial Key Laboratory of Digital Security, University of Science and Technology of China\\
    \textsuperscript{\rm 2}Microsoft\\
    \{ceekszx, zhoushutong, ericzhang, yyp3334522\}@mail.ustc.edu.cn, besttianyiwei@gmail.com, zhangwm@ustc.edu.cn
}

\begin{document}

\maketitle

\begin{figure*}[t]
\centering
\includegraphics[width=1.0\textwidth]{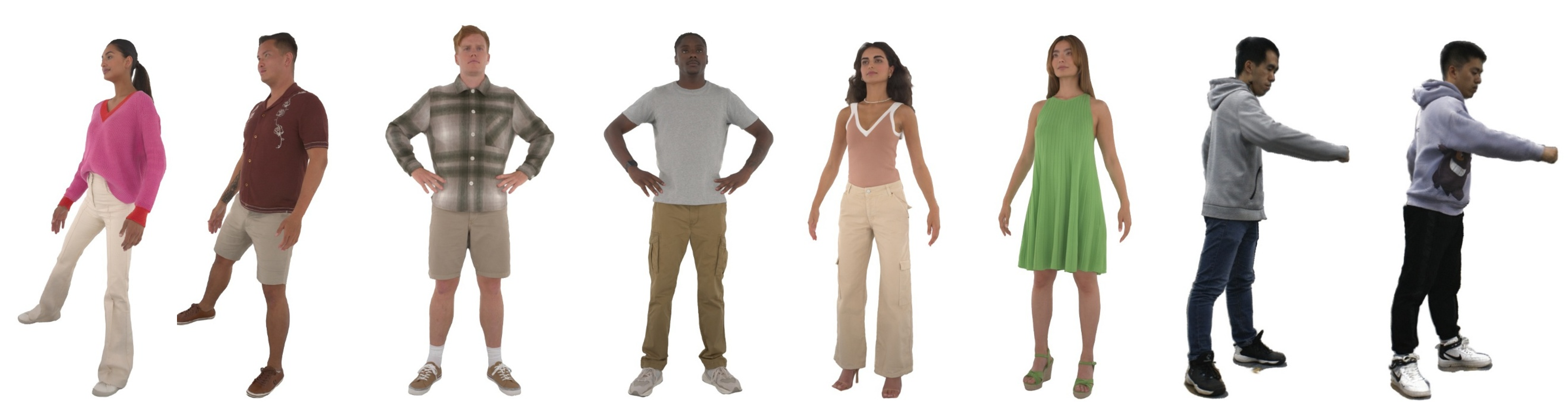}
\caption{\textbf{Expressive 3D Gaussian human avatars reconstructed by PUG.} Our method supports diverse subjects, clothing styles, body motions, and cross-pose driving while preserving subject-specific appearance and articulated details.}
\label{fig:teaser}
\end{figure*}

\begin{abstract}
Creating photorealistic and animatable human avatars with 3D Gaussian Splatting remains challenging under large articulated motion, where photometric optimization can trade off Gaussian center offsets against anisotropic rendered footprints and produce pose-specific geometry. We find that the deformation field used for animation already encodes local geometric cues about how Gaussian support should rotate, contract, and remain oriented. Based on this observation, we present PUG, a prior-guided framework that converts this LBS geometry into detached guidance for pose-dependent anisotropy while retaining residual prediction for non-kinematic effects. For expressive full-body avatars, PUG further combines local pose and global expression conditioning with higher-resolution deformation fields in articulation-dense hands and face regions. Experiments on three multi-view capture datasets show that PUG improves fidelity and perceptual quality over representative baselines. Driven-pose diagnostics show reduced non-geometric anisotropy, while monocular-video-driven and cross-pose animation demonstrate generalization to unseen poses. Our code is available at \url{https://github.com/ZhaoxinShi-beep/PUG}.
\end{abstract}

\section{Introduction}

Creating photorealistic and animatable human avatars is a central goal in computer vision and graphics~\cite{saito2019pifu,mildenhall2021nerf}, with applications in gaming, VR, and film production. A practical avatar must combine faithful view synthesis, stable articulated geometry, expressive body/hand/face control, and interactive rendering. These demands have driven representations from textured meshes and implicit fields to 3D Gaussian Splatting (3DGS)~\cite{kerbl20233d}, whose anisotropic primitives offer detailed geometry with real-time differentiable rasterization.

\begin{figure}[!t]
\centering
\includegraphics[width=0.97\columnwidth]{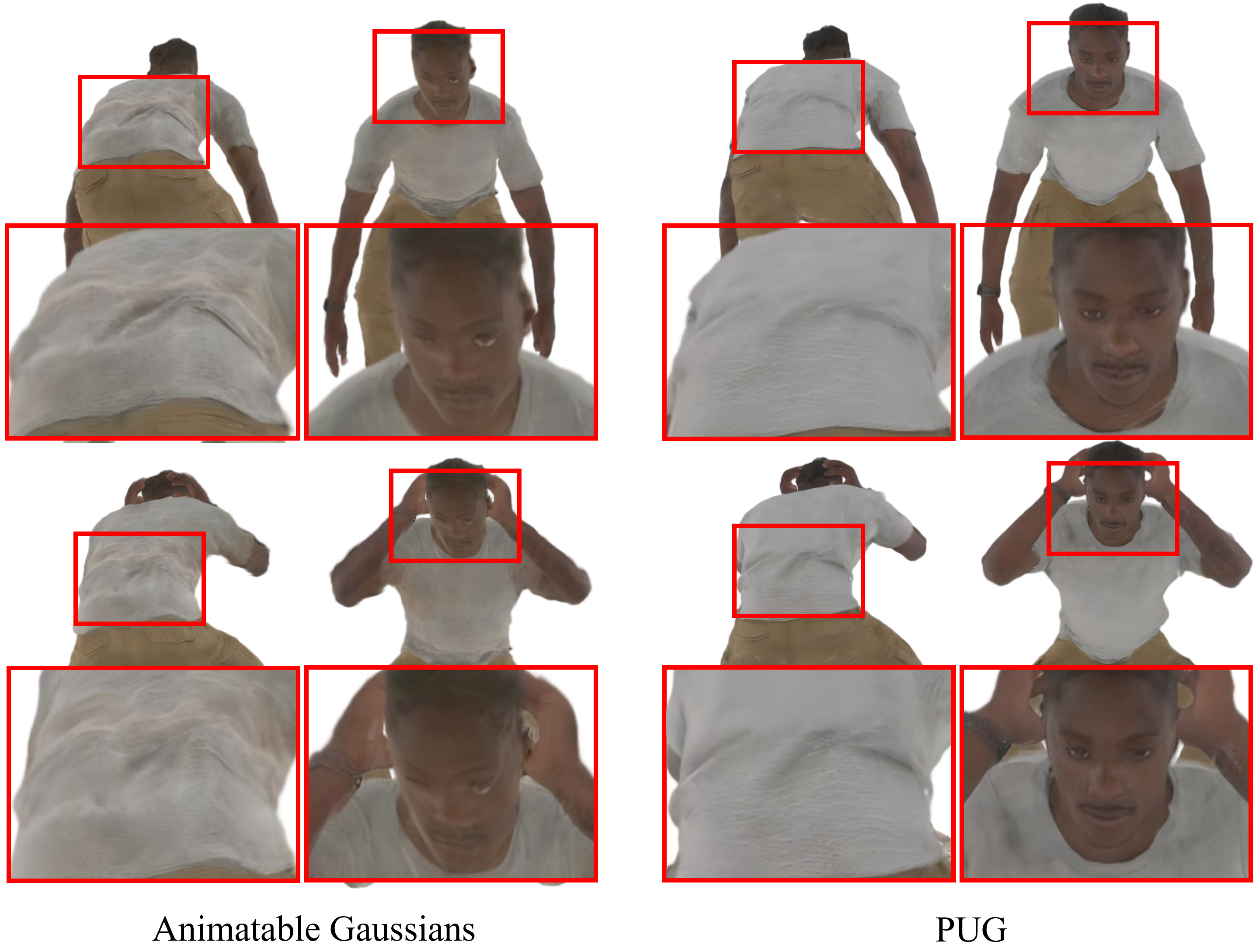}
\caption{\textbf{Failure under extreme motion.} Animatable Gaussians degrades under large articulation.}
\label{fig:intro_failure}
\end{figure}

Existing avatar methods span \emph{explicit} mesh/point representations~\cite{alldieck2018video,bagautdinov2021driving,habermann2021real,zheng2023pointavatar,wang2023neural,seth2025pocoloco,ye2025freecloth}, \emph{implicit} neural fields~\cite{peng2021neural,weng2022humannerf,peng2021animatable,jiang2023instantavatar,yu2023monohuman,guo2023vid2avatar,zhou2024animatable,zheng2023avatarrex}, and recent \emph{3DGS-based} avatars~\cite{hu2024gaussianavatar,qian20243dgs,li2024animatable,shao2024splattingavatar,pang2024ash,jiang2025uv,zielonka2025drivable,wu20244d,yang2024deformable}. Explicit methods provide controllable templates~\cite{loper2023smpl,pavlakos2019expressive} but are often limited by topology or sparse support; implicit fields offer flexible continuous geometry but remain costly to train and render. 3DGS improves the quality--speed trade-off by anchoring Gaussians to human templates, yet learned position and anisotropy residuals are still optimized from image losses through a shared rendered footprint. Under large articulation, this can produce highly anisotropic Gaussians whose local frames are not aligned with the underlying surface geometry, causing geometric collapse and detail loss, as shown in Figure~\ref{fig:intro_failure}.

Our key insight is that the deformation field used for animation should also reveal how local Gaussian support ought to be oriented and stretched. In a Linear Blend Skinning (LBS)-driven avatar, the same skinning weights and joint rotations that move a point encode local rotational blending and directional compression. We therefore present \textbf{PUG}, a framework that converts this deformation geometry into detached guidance for Gaussian anisotropy prediction. Rather than replacing learned residuals with a deterministic transform, PUG provides a pose-dependent geometric anchor and lets the residual network model non-kinematic effects such as cloth wrinkles and expression-dependent appearance.

The core of PUG is \emph{Deformation-Prior-Guided Anisotropy Modeling}. For each canonical Gaussian, we factorize an LBS-derived local deformation operator into pose-dependent rotation, anisotropic scale, and directional compression cues. A precomputed Surface Local Frame (SLF) anchors orientation in canonical space, and detached prior evaluation prevents geometry-derived guidance from reintroducing position--anisotropy gradient coupling.

To handle expressive full-body avatars, we build PUG on the Momentum Human Rig (MHR)~\cite{ferguson2025mhr}, which provides unified articulation of the body, hands, and face. The resulting high-dimensional pose and expression signals, together with dense articulation in the head and hands, motivate two additional designs: \emph{Adaptive Style Conditioning}, which routes local pose information through skinning weights and encodes facial expression as a global style code; and \emph{Hierarchical LBS Volumes}, which allocate higher-resolution deformation fields to articulation-dense regions.

Experiments on multi-view human capture datasets demonstrate that PUG consistently outperforms representative baselines, in both rendering fidelity and perceptual quality. Beyond standard reconstruction metrics, a driven-pose diagnostic shows that removing the deformation prior produces substantially more high-anisotropy Gaussians whose axes are not surface-aligned, supporting the motivation for detached geometric guidance. We further show that the reconstructed avatar generalizes to monocular video-driven animation under unseen poses.

Our contributions are as follows:
\begin{itemize}
\item We identify a position--anisotropy coupling issue in LBS-based 3DGS avatars and address it with \textbf{PUG}, a prior-guided anisotropy formulation deriving detached geometric priors from an LBS-based local deformation operator.
\item By factorizing the rotational-blend operator, the priors provide rotation, anisotropic scale, and directional compression cues. With a Surface Local Frame, they yield stable canonical guidance for anisotropy prediction without gradient coupling to the position branch.
\item We extend PUG to expressive full-body avatars with Adaptive Style Conditioning and Hierarchical LBS Volumes, using the Momentum Human Rig as the articulation model to improve articulation-aware conditioning and deformation fidelity in the head and hands.
\end{itemize}

\section{Related Work}

\subsection{Explicit Representation-based Animatable Avatars}

Parametric body models such as SMPL~\cite{loper2023smpl} and SMPL-X~\cite{pavlakos2019expressive} underpin most animatable avatar pipelines. Mesh-based methods build on these templates with differentiable rasterization or learned texture fields~\cite{alldieck2018video, bagautdinov2021driving, habermann2021real, xiang2021modeling}, while recent work further addresses garment geometry and dynamics~\cite{kim2022laplacianfusion, burov2021dynamic, xiang2022dressing, grigorev2023hood, santesteban2022snug, zheng2024physavatar}. Point-based methods such as PointAvatar~\cite{zheng2023pointavatar}, NPVA~\cite{wang2023neural}, FITE~\cite{lin2022learning}, PocoLoco~\cite{seth2025pocoloco}, and FreeCloth~\cite{ye2025freecloth} remove fixed connectivity and better handle loose clothing. However, mesh-based methods are constrained by topology, and point-based methods can suffer from sparse geometric support and temporal instability under complex deformations.

\begin{figure*}[t]
\centering
\includegraphics[width=0.89\textwidth]{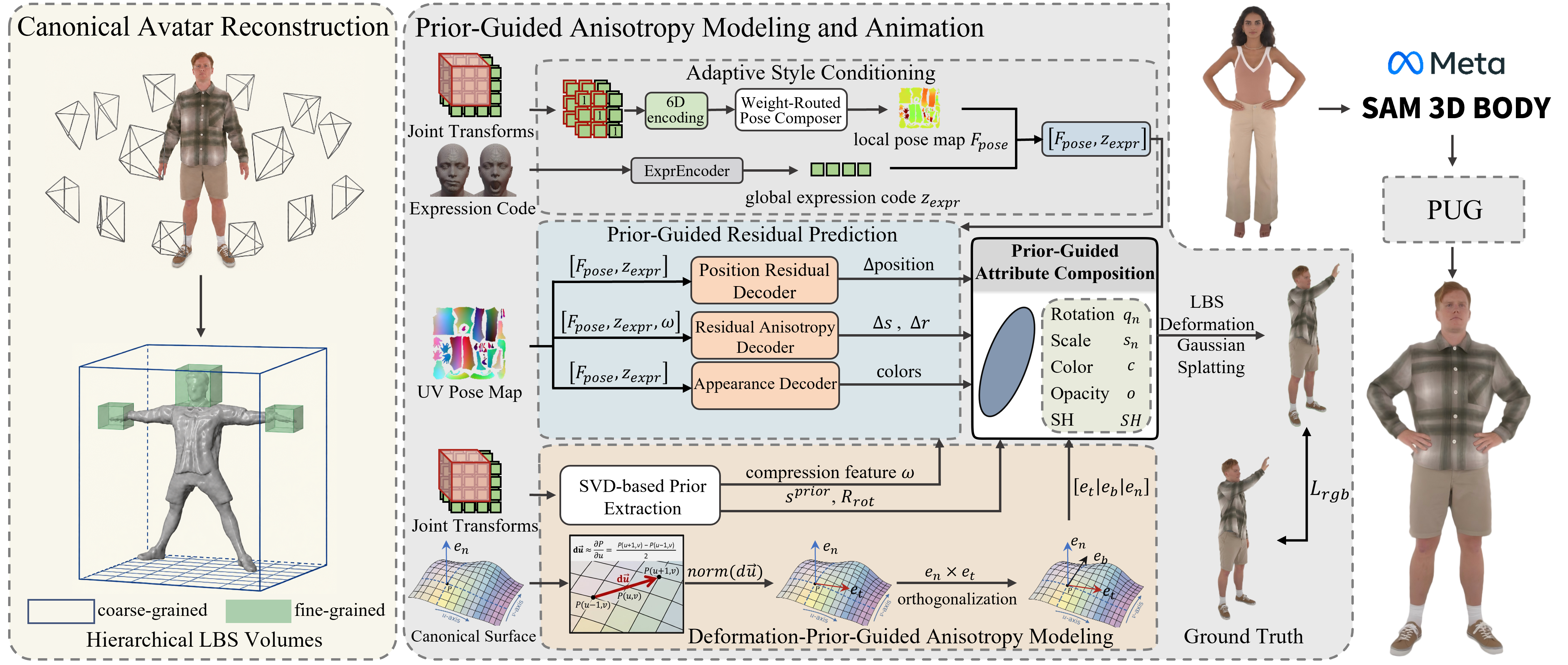}
\caption{\textbf{Overview of PUG.} We reconstruct canonical 3D Gaussians with \emph{Hierarchical LBS Volumes} for body-level and head/hand deformation fields. \emph{Deformation-Prior-Guided Anisotropy Modeling} factorizes an LBS-derived rotational-blend operator into rotation, log-scale, and compression cues anchored by a canonical Surface Local Frame. \emph{Adaptive Style Conditioning} injects local pose and global expression signals, while \emph{Prior-Guided Residual Prediction} refines the detached priors before LBS transport and differentiable Gaussian splatting.}
\label{fig:pipeline}
\end{figure*}

\subsection{Implicit Representation-based Animatable Avatars}

Implicit neural representations learn canonical geometry and appearance fields with pose-driven deformation. Neural Body~\cite{peng2021neural} and HumanNeRF~\cite{weng2022humannerf} achieve photorealistic free-view synthesis from sparse inputs, while InstantAvatar~\cite{jiang2023instantavatar}, MonoHuman~\cite{yu2023monohuman}, NeuMan~\cite{jiang2022neuman}, and Vid2Avatar~\cite{guo2023vid2avatar} extend monocular reconstruction with faster training or in-the-wild capability. Later work adopts signed distance fields for cleaner geometry~\cite{zhou2024animatable} and improves controllability through structured fields~\cite{peng2021animatable, zheng2023avatarrex, kim2024motion}, generalizable priors~\cite{wang2021metaavatar, huang2023one}, or disentangled appearance~\cite{xiao2024neca, chen2024meshavatar}. Despite their flexibility, volumetric sampling remains costly.

\subsection{3D Gaussian Splatting-based Animatable Avatars}

3DGS~\cite{kerbl20233d} has emerged as an efficient alternative for animatable avatars. Early methods such as 3DGS-Avatar~\cite{qian20243dgs}, GauHuman~\cite{hu2024gauhuman}, GaussianAvatar~\cite{hu2024gaussianavatar}, GART~\cite{lei2024gart}, and HUGS~\cite{kocabas2024hugs} deform canonical Gaussians via LBS or cages. ASH~\cite{pang2024ash} and UV~Gaussians~\cite{jiang2025uv} predict Gaussian parameters in texture space, while D3GA~\cite{zielonka2025drivable} uses tetrahedral cages and deformation-gradient transport. Hybrid and head-specific methods improve mesh consistency or high-fidelity rendering~\cite{shao2024splattingavatar, wen2024gomavatar, zhang2025guava, xu2024gaussian, saito2024relightable}. Recent expressive or high-speed full-body systems explore expression modeling and local predictors~\cite{shao2025degas, chen2025taoavatar, junkawitsch2025eva, zhan2025real}. These works highlight region-specific modeling, but offer limited control over whether Gaussian anisotropy remains aligned with the underlying geometry during articulation. Closest decomposition-based methods use deformation geometry mainly after prediction as direct transport: D3GA~\cite{zielonka2025drivable} uses cage-induced per-primitive gradients, while SurFhead~\cite{lee2025surfhead} transports covariance with a mesh-based deformation Jacobian. PUG instead brings this geometry into canonical-space anisotropy modeling, where a volumetric-skinning rotational-blend operator anchors residual scale and rotation prediction, keeping anisotropy tied to articulation without enforcing deterministic covariance transport and leaving residual networks to model non-kinematic effects.

\section{Method}
\label{sec:method}

\subsection{Preliminaries}
\label{sec:preliminary}

We represent an animatable avatar as a set of canonical 3D Gaussians $\mathcal{G}=\{g_n\}_{n=1}^{N}$, where each Gaussian is parameterized by center, covariance, opacity, and appearance attributes. Following 3DGS, the covariance is decomposed as
\begin{equation}
\Sigma = RSS^\top R^\top,
\label{eq:prelim_covariance}
\end{equation}
where $R\in SO(3)$ and diagonal $S\succ 0$ control Gaussian anisotropy. Given an articulation state, each canonical Gaussian center $\mathbf{x}$ is deformed to posed space as $\mathbf{x}'=T(\mathbf{x})$, and posed rendering uses standard differentiable Gaussian splatting with alpha compositing~\cite{kerbl20233d}. In animatable settings, each Gaussian's rendered footprint depends jointly on its posed position $\mathbf{x}'$ and anisotropy $(R,S)$, so optimizing them solely from photometric supervision can yield suboptimal anisotropy under large articulated motion. Our method addresses this by deriving explicit anisotropy guidance from the deformation field itself.

\subsection{Overview}
\label{sec:overview}
Figure~\ref{fig:pipeline} summarizes our framework. Instead of using the LBS deformation field only as a transport map, we exploit its local geometry to guide Gaussian anisotropy. PUG comprises four components: (i)~\textbf{Deformation-Prior-Guided Anisotropy Modeling}, extracting rotation, scale, and compression cues anchored by a Surface Local Frame; (ii)~\textbf{Adaptive Style Conditioning}, injecting local pose and global expression codes; (iii)~\textbf{Prior-Guided Residual Prediction}, refining Gaussian attributes while stopping prior gradients to the position branch; and (iv)~\textbf{Hierarchical LBS Volumes}, increasing deformation resolution for the head and hands.

\subsection{Deformation-Prior-Guided Anisotropy Modeling}
\label{sec:anisotropy}
Our key idea is to derive geometric priors from the local structure of the LBS deformation field in two steps. First, we factorize a local deformation operator to \emph{extract} raw rotation, scale, and directional compression cues. Because these raw cues lack a canonical reference frame and contain sign ambiguities, we next \emph{anchor} them through a precomputed Surface Local Frame, yielding a pose-dependent rotation prior $R_{\mathrm{prior}}$, a log-scale prior $\mathbf{s}^{\mathrm{prior}}$, and a directional compression feature $\boldsymbol{\omega}$ that jointly describe how each canonical Gaussian should orient, stretch, and contract under a given articulation state.

\subsubsection{Rotational-Blend Deformation Operator}

For a canonical point $\mathbf{x}$ with skinning weights $\{w_j\}$, the LBS map is
\begin{equation}
T(\mathbf{x})=\sum_j w_j(\mathbf{x})\bigl(R_j\mathbf{x}+\mathbf{t}_j\bigr).
\label{eq:lbs_map}
\end{equation}
Its Jacobian decomposes as
\begin{equation}
J_T(\mathbf{x}) = F(\mathbf{x}) + E(\mathbf{x}),
\qquad
F(\mathbf{x}) := \sum_j w_j(\mathbf{x})\,R_j,
\label{eq:decomposition_jacobian}
\end{equation}
where $F$ is a convex combination of joint rotations that captures pose-dependent rotational mixing, and $E$ contains weight-gradient terms proportional to $\nabla_{\mathbf{x}} w_j$. We deliberately construct anisotropy priors from $F$ rather than the full Jacobian $J_T$. This is a modeling approximation: $F$ is not the true local deformation gradient, but a \emph{kinematic surrogate} that isolates rotational blending, reduces to identity at rest pose (Proposition~4, appendix), and has singular values bounded by $1$ (Proposition~2, appendix). The omitted $E$ encodes spatially varying skinning-weight gradients that are geometrically relevant near joints but can exhibit interpolation artifacts when queried from discrete LBS volumes; effects not captured by this surrogate, including those from $E$, are left to the learned residual predictor. Since a weighted blend of rotations generally leaves $SO(3)$, $F$ cannot directly serve as an orientation prior; Eq.~\eqref{eq:proper_rotation_projection} extracts its closest proper rotation.

\subsubsection{Factorized Rotation, Scale, and Compression Priors}
\label{sec:svd_priors}

We compute
\begin{equation}
F = U\,\mathrm{diag}(\boldsymbol{\sigma})\,V^\top,
\qquad
\sigma_1 \ge \sigma_2 \ge \sigma_3 \ge 0,
\label{eq:svd}
\end{equation}
with $V=[\mathbf v_1 \mid \mathbf v_2 \mid \mathbf v_3]$, and derive rotation, scale, and directional compression priors from these factors.

\paragraph{Rotation prior.}
We define the rotation prior as the orientation-preserving Frobenius projection of $F$ onto $SO(3)$:
\begin{equation}
R_{\mathrm{rot}} = U D V^\top,
\qquad
D=\mathrm{diag}\!\bigl(1,\,1,\,\det(UV^\top)\bigr).
\label{eq:proper_rotation_projection}
\end{equation}
Then $R_{\mathrm{rot}}\in SO(3)$ minimizes $\|F-R\|_F^2$ over $R\in SO(3)$ (Proposition~1, appendix). This factor captures the pose-dependent rotational content of the blended deformation and is composed with a canonical surface reference frame below.

\paragraph{Scale prior.}
To avoid numerical issues when $F$ is rank-deficient or nearly singular, we define the stabilized log-scale prior
\begin{equation}
s_i^{\mathrm{prior}} = \log\!\bigl(\max(\sigma_i,\varepsilon)\bigr),
\qquad i=1,2,3,
\label{eq:scale_prior}
\end{equation}
with a small constant $\varepsilon\in(0,1]$. Since $F$ is a convex combination of rotations, all singular values satisfy $\sigma_i \le 1$ (Proposition~2), giving $s_i^{\mathrm{prior}}\le 0$ as a contraction-biased prior; any local expansion beyond kinematic contraction (e.g., cloth stretching near a bending joint) is delegated to the residual branch.

\paragraph{Directional compression feature.}
Local contraction induced by blended rotations cues geometry variation near articulated regions. We define compression intensity $a_\omega := 1-\sigma_3$; when $\sigma_3$ is simple, the right singular vector $\mathbf v_3$ gives the maximally compressed canonical direction up to sign. We form the 4D directional compression feature
\begin{equation}
\boldsymbol{\omega}
=
\bigl[\,\max(0,a_\omega),\;\widetilde{\mathbf v}_3\,\bigr]
\in \mathbb{R}^4,
\label{eq:wrinkle_feature}
\end{equation}
where $\widetilde{\mathbf v}_3$ is sign-resolved via a canonical tangent reference (below). Under Proposition~2, $\sigma_3\le 1$, so $\max(0,\cdot)$ is a numerical safeguard. If $\sigma_3$ is repeated, only $a_\omega$ is theoretically unique while $\widetilde{\mathbf v}_3$ serves as an auxiliary cue. Proposition~3 and visualizations in the appendix analyze how blended rotations induce compression strength and directions.

\subsubsection{Surface Local Frame and Prior Composition}
\label{sec:slf}

We precompute a static Surface Local Frame (SLF) at each canonical point by constructing a right-handed orthonormal basis from the surface normal $\hat{\mathbf{n}}$ and UV tangent $\partial P/\partial u$, yielding $R_{\mathrm{SLF}} = [\mathbf{e}_t \mid \mathbf{e}_b \mid \mathbf{e}_n]$. Composing $R_{\mathrm{rot}}$ (Eq.~\eqref{eq:proper_rotation_projection}) with this canonical frame gives the full orientation prior:
\begin{equation}
R_{\mathrm{prior}} = R_{\mathrm{rot}}\,R_{\mathrm{SLF}}.
\label{eq:rotation_prior}
\end{equation}
At rest pose, $R_j=I$ for all joints, so $F=I$, $R_{\mathrm{rot}}=I$, and $R_{\mathrm{prior}}=R_{\mathrm{SLF}}$; thus the third prior axis aligns with the canonical surface normal (Proposition~4), anchoring anisotropy before residual learning. The SLF tangent $\mathbf{e}_t$ also resolves the sign ambiguity of $\mathbf{v}_3$: we set $\widetilde{\mathbf v}_3 = \mathbf v_3$ if $\langle \mathbf v_3,\mathbf e_t\rangle \ge 0$ and $-\mathbf v_3$ otherwise, completing $\boldsymbol{\omega}$ in Eq.~\eqref{eq:wrinkle_feature}.

\subsection{Adaptive Style Conditioning}
\label{sec:conditioning}

MHR introduces a richer articulation space than standard body rigs, with high-dimensional pose and facial expression signals. We condition the avatar using two complementary mechanisms: skinning-weight-routed local pose features and a global expression code.

\paragraph{Skinning-weight-routed local pose conditioning.}
Rather than encoding all joint rotations into a single global vector, we form a per-Gaussian local pose feature using the same skinning weights as deformation,
\begin{equation}
\mathbf{f}_n = \sum_j w_{nj}\,\mathbf{r}^{6D}_j \in \mathbb{R}^6,
\label{eq:local_pose_feature}
\end{equation}
where $\mathbf{r}^{6D}_j = [R_{j,:,0},\, R_{j,:,1}]$ is the continuous 6D rotation representation~\cite{zhou2019continuity}. Setting the root joint rotation to identity ensures $\mathbf f_n$ encodes articulation rather than global orientation. Rasterizing $\mathbf{f}_n$ over canonical UV space yields a spatially varying local pose map $\mathbf{F}_{pose}\in\mathbb{R}^{H\times W\times 6}$ that preserves spatial specificity while sharing kinematic routing with deformation.

\begin{table*}[t]
\centering
\setlength{\tabcolsep}{2.2pt}
\small
\begin{tabular}{@{}l ccccc cccc cccc@{}}
\toprule
& \multicolumn{5}{c}{ActorsHQ (7 subjects)} & \multicolumn{4}{c}{THUman4.0 (2 subjects)} & \multicolumn{4}{c}{AvatarReX (2 subjects)} \\
\cmidrule(lr){2-6}\cmidrule(lr){7-10}\cmidrule(lr){11-14}
Method & H-PSNR$\uparrow$ & SSIM$\uparrow$ & LPIPS$\downarrow$ & FID$\downarrow$ & FPS$\uparrow$ & H-PSNR$\uparrow$ & SSIM$\uparrow$ & LPIPS$\downarrow$ & FID$\downarrow$ & H-PSNR$\uparrow$ & SSIM$\uparrow$ & LPIPS$\downarrow$ & FID$\downarrow$ \\
\midrule
PoseVocab & 17.72 & 0.8709 & 0.0750 & 130.27 & 0.04 & 18.92 & 0.9077 & 0.1403 & 107.08 & 17.82 & 0.8549 & 0.1321 & 116.00 \\
Mesh Avatar & 19.71 & 0.8509 & 0.0593 & 124.74 & \underline{14.76} & 16.09 & 0.8473 & 0.0596 & 138.65 & 17.09 & 0.7821 & 0.0632 & 129.27 \\
TAVA & 20.49 & 0.8691 & 0.0810 & 85.41 & 0.003 & 17.93 & 0.6127 & 0.1173 & 88.32 & 16.89 & 0.6505 & 0.1105 & 93.78 \\
D3GA & 18.76 & 0.6185 & 0.1714 & 59.97 & 13.96 & 18.56 & 0.6266 & 0.2289 & 48.73 & 19.70 & 0.5784 & 0.2431 & 45.89 \\
MMLPHuman & 22.15 & 0.6317 & 0.1039 & 52.78 & \textbf{82.07} & \underline{24.16} & 0.8842 & 0.0878 & 27.77 & 22.76 & \underline{0.9388} & 0.0826 & 29.49 \\
Animatable Gaussians & 22.78 & 0.9014 & 0.0370 & 44.66 & 7.53 & 23.43 & \underline{0.9413} & \underline{0.0448} & \textbf{26.79} & \underline{24.87} & 0.8865 & \underline{0.0476} & \underline{25.23} \\
\midrule
PUG (SMPL-X) & \underline{24.58} & \underline{0.9232} & \underline{0.0320} & \underline{44.19} & 9.92 & -- & -- & -- & -- & -- & -- & -- & -- \\
PUG (MHR) & \textbf{25.16} & \textbf{0.9282} & \textbf{0.0313} & \textbf{38.47} & 10.41 & \textbf{25.58} & \textbf{0.9797} & \textbf{0.0402} & \underline{27.13} & \textbf{27.87} & \textbf{0.9760} & \textbf{0.0299} & \textbf{19.27} \\
\bottomrule
\end{tabular}
\caption{\textbf{Comparison with State of the Art.} Quantitative results across ActorsHQ (7 subjects), THUman4.0 (2 subjects), and AvatarReX (2 subjects); all methods use identical per-subject splits. Best and second-best results are bold and underlined.}
\label{tab:comparison}
\end{table*}

\paragraph{Global expression conditioning.}
Because facial expression coefficients are not naturally localized by skeletal skinning, we map MHR's 72D expression vector $\mathbf{e}_{\mathrm{face}}$ through a lightweight MLP to a global latent code $\mathbf{z}_{\mathrm{expr}}=\mathrm{ExprEncoder}(\mathbf{e}_{\mathrm{face}})$, separating expression-driven appearance changes from pose-driven local geometry.

\subsection{Prior-Guided Residual Prediction}
\label{sec:prediction}

\paragraph{Residual prediction.}
We rasterize per-Gaussian compression features $\boldsymbol{\omega}$ to a UV map $\mathbf{\Omega}\in\mathbb{R}^{H\times W\times 4}$ and concatenate it with $\mathbf{F}_{pose}$. A StyleUNet~\cite{wang2023styleavatar} conditioned on $\mathbf{z}_{\mathrm{expr}}$ predicts dense residual maps
\begin{equation}
(\Delta \mathbf{S},\; \Delta \mathbf{R})
=
g_{\theta}\!\left([\mathbf{\Omega},\mathbf{F}_{pose}];\mathbf{z}_{\mathrm{expr}}\right),
\label{eq:attribute_condition}
\end{equation}
where $\Delta \mathbf{S}\in\mathbb{R}^{H\times W\times 3}$ and $\Delta \mathbf{R}\in\mathbb{R}^{H\times W\times 4}$. Per-Gaussian residuals are sampled in UV space and combined with the priors in canonical space before LBS transport:
\begin{equation}
\begin{aligned}
\mathbf{s}_n
&=
\exp\!\left(\mathbf{s}^{0}_n+\mathbf{s}^{\mathrm{prior}}_n+\Delta\mathbf{s}_n\right),\\
\mathbf{q}_n
&=
\operatorname{norm}\!\left(\mathbf{q}^{\mathrm{prior}}_n \otimes \Delta\mathbf{q}_n\right),
\end{aligned}
\label{eq:final_anisotropy}
\end{equation}
where $\mathbf{s}^{0}_n$ is the canonical log-scale, $\mathbf{q}^{\mathrm{prior}}_n$ is converted from $R_{\mathrm{prior}}$ (Eq.~\eqref{eq:rotation_prior}), and $\otimes$ denotes quaternion multiplication. A separate position head predicts canonical offsets $\Delta\mathbf{x}_n$ from the UV position map, giving $\mathbf{x}_n=\mathbf{x}^{0}_n+\Delta\mathbf{x}_n$, after which $(\mathbf{x}_n,\mathbf{s}_n,\mathbf{q}_n)$ are deformed to posed space by standard LBS. All geometry-derived priors are evaluated at the detached query $\bar{\mathbf{x}}=\operatorname{sg}(\mathbf{x})$, blocking prior gradients to the position branch (Proposition~5, appendix) and avoiding instability from ill-conditioned SVD cases.

\paragraph{Appearance prediction.}
The color head predicts RGB attributes in the same UV domain from the live UV position map and a view-direction feature. Expression coefficients modulate the color style code through $\mathbf{z}_{\mathrm{expr}}$, so the decoder learns canonical appearance plus pose-, view-, and expression-dependent residual changes. We do not assume that pose and expression alone determine color; they condition a UV-space appearance network whose spatial input remains the subject-specific clothed canonical map.

\subsection{Hierarchical LBS Volumes}
\label{sec:hierarchical_volumes}

MHR's 127-joint articulation places high spatial demands on skinning-weight queries in the hands and face, where many joints occupy compact regions. We therefore use hierarchical LBS volumes: a global $128^3$ body volume plus $256^3$ local volumes for the head and each hand. Queries sample the global volume first; inside a local region, corresponding joint weights are overridden by the local volume, blended near boundaries, and renormalized, preserving a compact global field while increasing effective resolution in articulation-dense regions.

\begin{figure*}[t]
\centering
\includegraphics[width=0.87\textwidth]{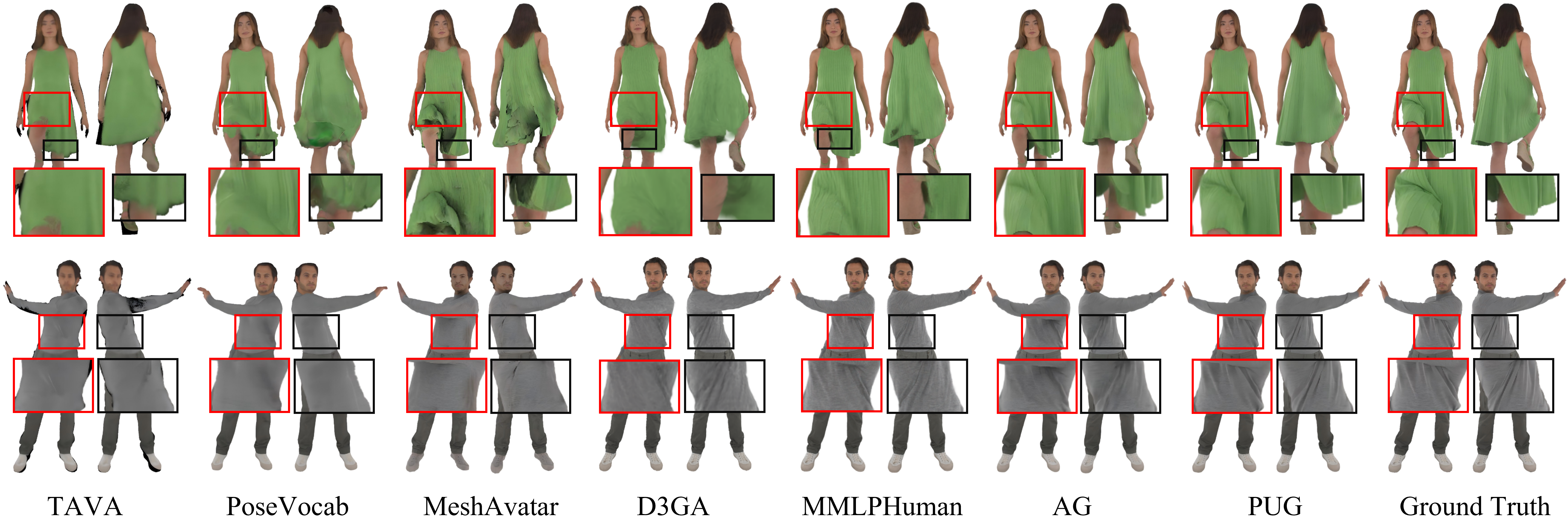}
\caption{\textbf{Qualitative Comparison.} Novel-view renderings across methods. PUG produces sharper details and more faithful geometry in articulation-dense regions. AG denotes Animatable Gaussians.}
\label{fig:qualitive_compare}
\end{figure*}

\begin{figure*}[t]
\centering
\includegraphics[width=0.87\textwidth]{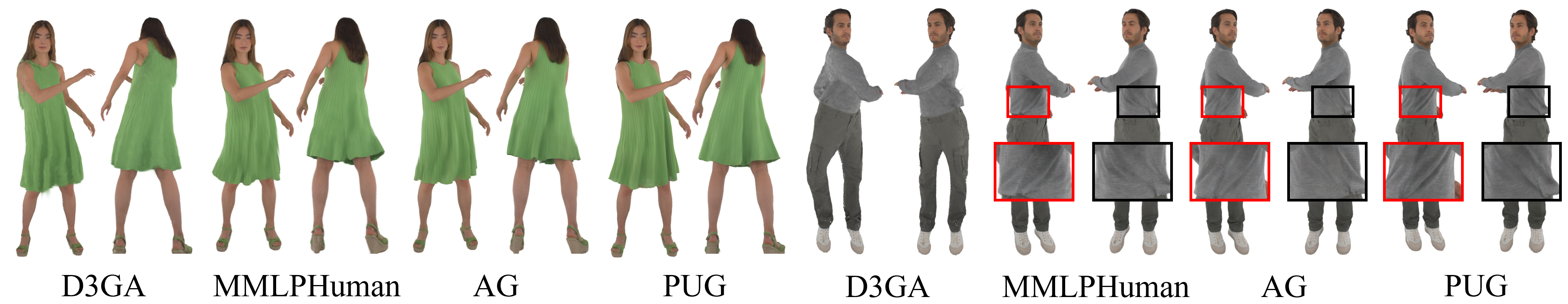}
\caption{\textbf{Cross-Pose Driving Comparison.} Under novel driving poses, PUG preserves garment folds and subject-specific details better than D3GA, MMLPHuman, and Animatable Gaussians. AG denotes Animatable Gaussians.}
\label{fig:crossdrive}
\end{figure*}

\section{Experiments}
\label{sec:experiments}
\subsection{Experimental Setup}
\label{sec:setup}

\paragraph{Datasets and splits.}
We evaluate on three synchronized multi-view capture datasets: \textbf{ActorsHQ}~\cite{icsik2023humanrf} (7 subjects), \textbf{THUman4.0}~\cite{zheng2022structured} (2 subjects), and \textbf{AvatarReX}~\cite{zheng2023avatarrex} (2 subjects). Each subject-specific avatar is trained on consecutive frames from selected camera views, with remaining frames and views reserved for novel-pose and novel-view evaluation; driving an avatar with another identity's motion tests novel-pose transfer, and cross-dataset motion transfer serves as out-of-distribution (OOD) driving (detailed split protocols are provided in the appendix).

\paragraph{Metrics and implementation.}
We report H-PSNR (PSNR within the foreground mask), SSIM~\cite{wang2004image}, LPIPS (VGG)~\cite{zhang2018unreasonable}, and FID~\cite{heusel2017gans} (on foreground-masked white-background images). Each clothed canonical template is unwrapped to a $512{\times}512$ UV domain (about 150K valid-surface Gaussians within fixed topology). Main models use 800K Adam iterations ($\text{lr}=5\times10^{-4}$, $\beta_1=0.9$) with $\ell_1$/SSIM/LPIPS losses weighted 0.8/0.1/0.1. FPS is measured at $1024{\times}1024$ on one A6000 including deformation, conditioning, and rasterization.

\subsection{Comparison with State of the Art}
\label{sec:comparison}

We compare against six public-code baselines retrained on identical splits: Animatable Gaussians~\cite{li2024animatable}, D3GA~\cite{zielonka2025drivable}, MMLPHuman~\cite{zhan2025real}, TAVA~\cite{li2022tava}, PoseVocab~\cite{li2023posevocab}, and Mesh Avatar~\cite{chen2024meshavatar} (AvatarReX~\cite{zheng2023avatarrex}, TaoAvatar~\cite{chen2025taoavatar}, DEGAS~\cite{shao2025degas}, and EVA~\cite{junkawitsch2025eva} lack public code or a matching setup). Table~\ref{tab:comparison} shows that PUG (MHR) achieves the best H-PSNR, SSIM, and LPIPS across all three datasets: on ActorsHQ it improves H-PSNR by 2.38\,dB over Animatable Gaussians, 3.01\,dB over MMLPHuman, and 6.40\,dB over D3GA with the best FID (38.47) at 10.41\,FPS; on THUman4.0 and AvatarReX it surpasses Animatable Gaussians by 2.15\,dB and 3.00\,dB, respectively, attaining the best AvatarReX FID (19.27) and comparable THUman4.0 FID (27.13 vs.\ 26.79). The SMPL-X variant also outperforms all non-PUG baselines on ActorsHQ, confirming that gains do not rely solely on MHR. Figures~\ref{fig:qualitive_compare} and~\ref{fig:crossdrive} show qualitative comparisons; per-subject breakdowns and extra visuals appear in the appendix.

\begin{figure}[t]
\centering
\includegraphics[width=0.83\columnwidth]{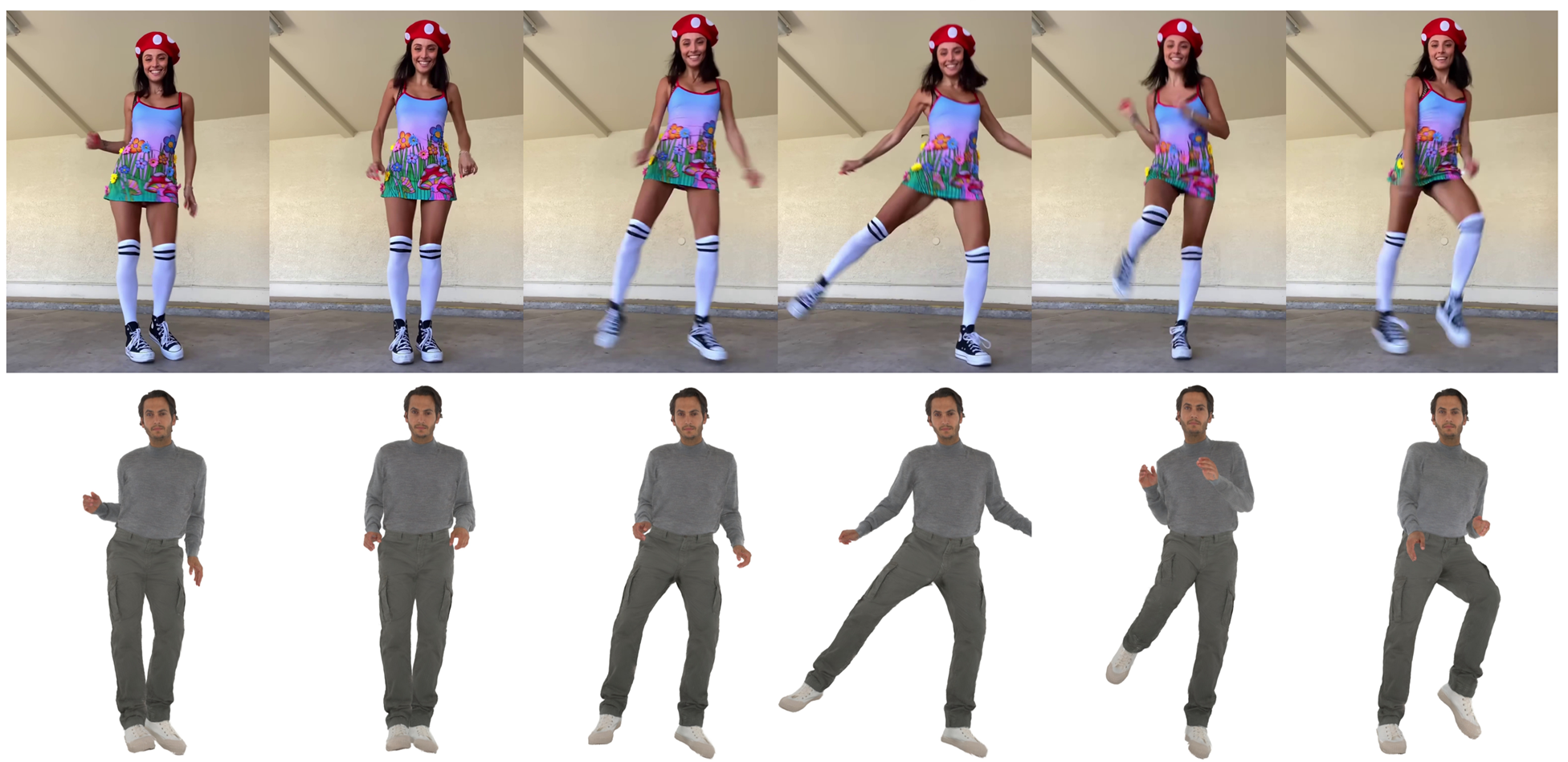}
\caption{\textbf{Monocular Video-Driven Animation.} Our multi-view-trained avatar can be driven by monocular video while preserving coherent body articulation and hand gestures.}
\label{fig:mono}
\end{figure}

\paragraph{Qualitative and monocular-driven results.}
Figure~\ref{fig:crossdrive} shows cross-pose driving under novel poses: PUG preserves garment folds and facial details better than baselines with fewer distortions under large articulation. With skeleton states from SAM 3D BODY~\cite{yang2026sam}, PUG can also be driven by monocular video (Figure~\ref{fig:mono}), maintaining coherent body motion and hand gestures; additional identities and novel views are in the appendix.

\subsection{Ablation Study}
\label{sec:ablation}
Table~\ref{tab:ablation} isolates each component on 3 ActorsHQ subjects by disabling it while keeping all other settings fixed.

\begin{table}[t]
\centering
\setlength{\tabcolsep}{3.2pt}
\small
\begin{tabular}{@{}l cccc@{}}
\toprule
Configuration & H-PSNR$\uparrow$ & SSIM$\uparrow$ & LPIPS$\downarrow$ & FID$\downarrow$ \\
\midrule
w/o Deform.\ Prior + SLF & 24.54 & 0.6976 & 0.0603 & 54.06 \\
w/o Deform.\ Prior & 24.61 & 0.6997 & 0.0628 & 77.84 \\
w/o Surface Local Frame & 24.55 & 0.6996 & 0.0628 & 69.83 \\
w/o Compression Feature $\boldsymbol{\omega}$ & 24.80 & 0.6828 & 0.0601 & 52.45 \\
\midrule
w/o stop-gradient & \underline{25.15} & \underline{0.7079} & \underline{0.0575} & 52.03 \\
\midrule
w/ global pose style & 24.54 & 0.7009 & 0.0625 & 54.72 \\
w/ zero pose map & 24.23 & 0.6993 & 0.0655 & \underline{41.47} \\
\midrule
Full (PUG) & \textbf{26.01} & \textbf{0.7344} & \textbf{0.0484} & \textbf{35.77} \\
\bottomrule
\end{tabular}
\caption{\textbf{Ablation Study.} ActorsHQ results averaged over 3 subjects (Actor01, Actor04, Actor06) with identical training settings.}
\label{tab:ablation}
\end{table}

\paragraph{Deformation prior, stop-gradient, and conditioning.}
``w/o Deform.\ Prior'' removes factorized rotation, scale, and compression cues while keeping SLF; ``w/o Deform.\ Prior + SLF'' removes both. Dropping all geometry-derived priors lowers H-PSNR by 1.47\,dB, while retaining SLF alone gives minimal recovery (24.61 vs.\ 24.54\,dB), showing that factorized cues carry most of the benefit. Dropping $\boldsymbol{\omega}$ costs 1.21\,dB, confirming its conditioning value beyond singular values. Removing stop-gradient costs 0.86\,dB by re-coupling position and anisotropy optimization, while global or zero pose maps cost 1.47/1.78\,dB, underscoring spatial specificity. Visual ablations appear in the appendix.

\paragraph{Auxiliary ablations.}
Table~\ref{tab:auxiliary_ablations} reports two auxiliary studies on Actor06. Hierarchical volumes improve H-PSNR by 0.61\,dB and LPIPS by 21.7\% over a single $128^3$ volume with comparable FID (25.77 vs.\ 26.32). Comparing skeletons with all PUG modules fixed, MHR improves H-PSNR by 0.72\,dB over SMPL-X.

\begin{table}[t]
\centering
\setlength{\tabcolsep}{4.0pt}
\small
\begin{tabular}{@{}l cccc@{}}
\toprule
Configuration & H-PSNR$\uparrow$ & SSIM$\uparrow$ & LPIPS$\downarrow$ & FID$\downarrow$ \\
\midrule
\multicolumn{5}{@{}l}{\textit{Hierarchical LBS volumes}} \\
w/ single $128^3$ volume & \underline{26.32} & \underline{0.7837} & \underline{0.0378} & \underline{26.32} \\
Hierarchical (PUG) & \textbf{26.93} & \textbf{0.8162} & \textbf{0.0296} & \textbf{25.77} \\
\midrule
\multicolumn{5}{@{}l}{\textit{Skeleton comparison}} \\
SMPL-X & \underline{28.87} & \underline{0.7935} & \underline{0.0425} & \textbf{17.44} \\
MHR (PUG) & \textbf{29.59} & \textbf{0.8011} & \textbf{0.0362} & \underline{18.08} \\
\bottomrule
\end{tabular}
\caption{\textbf{Auxiliary Ablations.} Volume-resolution and skeleton comparisons on Actor06.}
\label{tab:auxiliary_ablations}
\end{table}

\begin{table}[t]
\centering
\setlength{\tabcolsep}{2.4pt}
\small
\begin{tabular}{@{}l cccc@{}}
\toprule
Configuration & H-PSNR$\uparrow$ & SSIM$\uparrow$ & LPIPS$\downarrow$ & Misalign.$\downarrow$ \\
\midrule
\multicolumn{5}{@{}l}{\textit{Prior parameterization (cached weights)}} \\
Quaternion averaging & 20.701 & 0.9257 & -- & \textbf{3.85\%} \\
Direct cov.\ transport & \underline{20.950} & \underline{0.9311} & \textbf{0.0616} & 7.57\% \\
Full (PUG) & \textbf{20.977} & \textbf{0.9321} & \underline{0.0618} & \underline{6.78\%} \\
\midrule
\multicolumn{5}{@{}l}{\textit{Prior operator (continuous weight field)}} \\
Full Jacobian $J_T$ & 20.924 & 0.9316 & \textbf{0.0614} & 10.06\% \\
Surrogate $F$ (PUG) & \textbf{20.986} & \textbf{0.9326} & 0.0615 & \textbf{5.65\%} \\
\bottomrule
\end{tabular}
\caption{\textbf{Controlled Prior Comparisons.} Evaluation on 654 held-out Actor01 targets. Misalign.\ reports the fraction of posed Gaussians with condition number $\kappa>100$ and shortest-axis/surface-normal alignment $<0.5$ (details in the appendix).}
\label{tab:controlled_priors}
\end{table}

\begin{figure}[!tb]
\centering
\includegraphics[width=0.82\columnwidth]{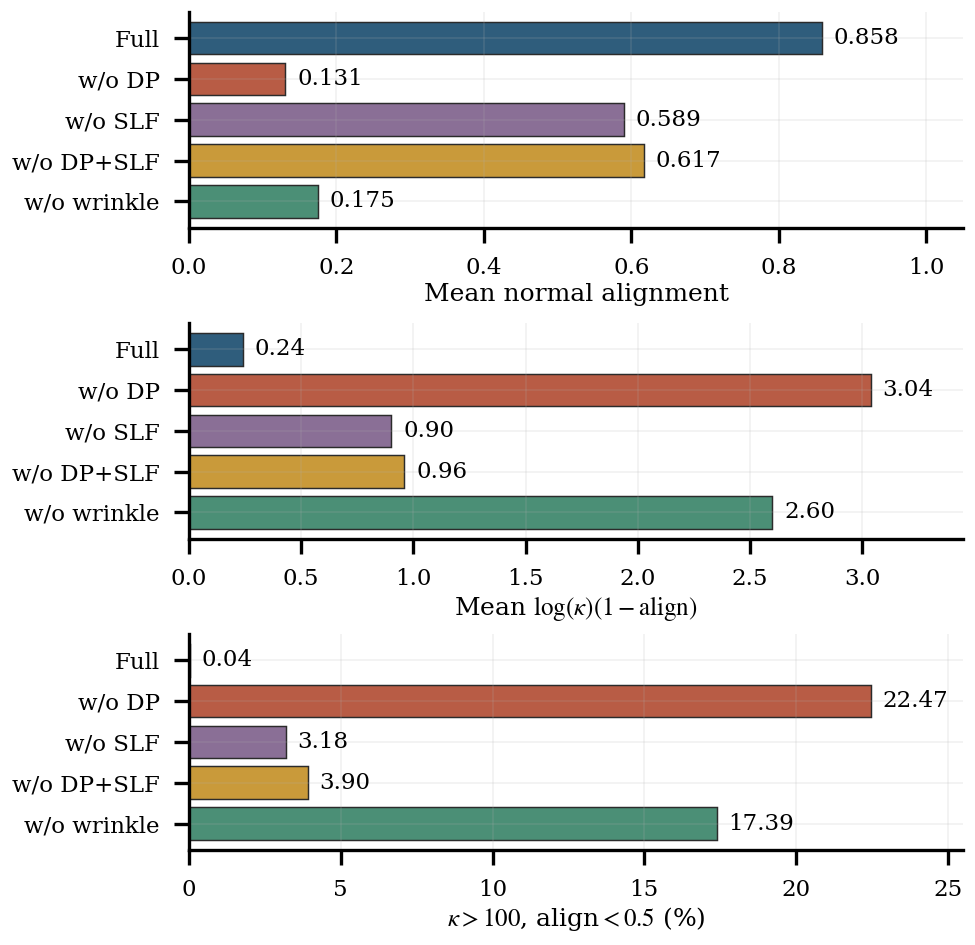}
\caption{\textbf{Driven-Pose Anisotropy Diagnostic.} On 500 held-out Actor01 driven frames, the Full Model preserves higher surface-normal alignment, lower non-geometric anisotropy $\log(\kappa)(1-\mathrm{align})$, and fewer high-anisotropy misaligned Gaussians. DP denotes deformation prior.}
\label{fig:e1_diagnostics}
\end{figure}

\subsection{Analysis}
\label{sec:analysis}

\paragraph{Controlled geometric prior alternatives.}
To validate our factorized prior parameterization and kinematic surrogate $F$ against geometry-guided alternatives and the full Jacobian $J_T=F+E$, we run controlled comparisons on 654 held-out Actor01 targets under identical supervision (Table~\ref{tab:controlled_priors}). First, comparing PUG against direct covariance transport ($FCF^\top$) and hemisphere-aligned quaternion averaging shows PUG attains the highest H-PSNR (20.977 vs.\ 20.950/20.701\,dB) and SSIM (0.9321 vs.\ 0.9311/0.9257) with fewer extreme posed misalignments than transport (6.78\% vs.\ 7.57\%), while LPIPS slightly favors transport (0.0616 vs.\ 0.0618). Quaternion averaging lowers extreme misalignment (3.85\%) but reduces fidelity, reflecting weaker consistency between averaged rotations and contraction cues. Second, on a shared continuous weight field, $F$ and $J_T$ yield mixed image rankings (20.986 vs.\ 20.924\,dB; 0.9326 vs.\ 0.9316 SSIM; 0.0615 vs.\ 0.0614 LPIPS), while $F$ sharply reduces extreme misalignment (5.65\% vs.\ 10.06\%), confirming that omitting $E$ curbs anisotropy spikes with comparable fidelity. Regional and detailed anisotropy analyses appear in the appendix.

\paragraph{Driven-pose anisotropy diagnostic.}
We test position--anisotropy coupling on 500 held-out driven Actor01 frames via canonical offset magnitude, $\kappa$, local-$z$/normal alignment, and $\log(\kappa)(1-\mathrm{align})$ (definitions in the appendix). In Figure~\ref{fig:e1_diagnostics}, the Full Model keeps high alignment (0.858) and low score (0.24); removing the deformation prior drops alignment to 0.131, raises score to 3.04, and increases misaligned high-anisotropy Gaussians ($\kappa>100$, alignment $<0.5$) from 0.04\% to 22.47\%. Removing SLF, both DP and SLF, or the wrinkle branch also degrades alignment (0.589/0.617/0.175) and score (0.90/0.96/2.60). Thus priors steer anisotropy toward surface-consistent directions under driven motion, and visualizations in the appendix show $a_\omega$ concentrating at joints with $\widetilde{\mathbf{v}}_3$ orthogonal to rotation axes.

\section{Conclusion}
\label{sec:conclusion}

We presented PUG, a prior-guided 3DGS avatar framework that uses local LBS deformation geometry to guide pose-dependent Gaussian anisotropy. Factorizing a rotational-blend operator, anchoring cues with a surface local frame, and evaluating priors with stop-gradient provide a geometric anchor while leaving residual networks to model non-kinematic effects, distinguishing PUG from deterministic covariance transport while preserving residual flexibility. Results across three datasets, controlled prior comparisons, and driven-pose diagnostics validate this formulation. Future work will address omitted weight-gradient terms, rig-template dependence, and fixed-topology Gaussians for loose garments.

\section*{Acknowledgments}
This work was supported in part by the Natural Science Foundation of China under Grant 62372423 and U2336206.

\bibliography{aaai2027}

\begin{thebibliography}{67}
\providecommand{\natexlab}[1]{#1}

\bibitem[{Alldieck et~al.(2018)Alldieck, Magnor, Xu et~al.}]{alldieck2018video}
Alldieck, T.; Magnor, M.; Xu, W.; et~al. 2018.
\newblock Video based reconstruction of 3d people models.
\newblock In \emph{CVPR}, 8387--8397.

\bibitem[{Bagautdinov et~al.(2021)Bagautdinov, Wu, Simon
  et~al.}]{bagautdinov2021driving}
Bagautdinov, T.; Wu, C.; Simon, T.; et~al. 2021.
\newblock Driving-signal aware full-body avatars.
\newblock \emph{ACM Transactions on Graphics (TOG)}, 40(4): 1--17.

\bibitem[{Burov, Nie{\ss}ner, and Thies(2021)}]{burov2021dynamic}
Burov, A.; Nie{\ss}ner, M.; and Thies, J. 2021.
\newblock Dynamic surface function networks for clothed human bodies.
\newblock In \emph{ICCV}, 10754--10764.

\bibitem[{Chen et~al.(2025)Chen, Hu, Wang et~al.}]{chen2025taoavatar}
Chen, J.; Hu, J.; Wang, G.; et~al. 2025.
\newblock Taoavatar: Real-time lifelike full-body talking avatars for augmented
  reality via 3d gaussian splatting.
\newblock In \emph{CVPR}, 10723--10734.

\bibitem[{Chen et~al.(2024)Chen, Zheng, Li et~al.}]{chen2024meshavatar}
Chen, Y.; Zheng, Z.; Li, Z.; et~al. 2024.
\newblock Meshavatar: Learning high-quality triangular human avatars from
  multi-view videos.
\newblock In \emph{ECCV}, 250--269. Springer.

\bibitem[{Cheng et~al.(2023)Cheng, Chen, Fan, Yin, Chen, Cai, Wang, Gao, Yu,
  Lin et~al.}]{cheng2023dnarendering}
Cheng, W.; Chen, R.; Fan, S.; Yin, W.; Chen, K.; Cai, Z.; Wang, J.; Gao, Y.;
  Yu, Z.; Lin, Z.; et~al. 2023.
\newblock Dna-rendering: A diverse neural actor repository for high-fidelity
  human-centric rendering.
\newblock In \emph{2023 IEEE/CVF International Conference on Computer Vision
  (ICCV)}, 19925--19936. IEEE.

\bibitem[{Ferguson et~al.(2025)Ferguson, Osman, Bescos
  et~al.}]{ferguson2025mhr}
Ferguson, A.; Osman, A.~A.; Bescos, B.; et~al. 2025.
\newblock Mhr: Momentum human rig.
\newblock \emph{arXiv preprint arXiv:2511.15586}.

\bibitem[{Grigorev, Black, and Hilliges(2023)}]{grigorev2023hood}
Grigorev, A.; Black, M.~J.; and Hilliges, O. 2023.
\newblock Hood: Hierarchical graphs for generalized modelling of clothing
  dynamics.
\newblock In \emph{CVPR}, 16965--16974.

\bibitem[{Guo et~al.(2023)Guo, Jiang, Chen et~al.}]{guo2023vid2avatar}
Guo, C.; Jiang, T.; Chen, X.; et~al. 2023.
\newblock Vid2avatar: 3d avatar reconstruction from videos in the wild via
  self-supervised scene decomposition.
\newblock In \emph{CVPR}, 12858--12868.

\bibitem[{Habermann et~al.(2021)Habermann, Liu, Xu et~al.}]{habermann2021real}
Habermann, M.; Liu, L.; Xu, W.; et~al. 2021.
\newblock Real-time deep dynamic characters.
\newblock \emph{ACM Transactions on Graphics (ToG)}, 40(4): 1--16.

\bibitem[{Heusel et~al.(2017)Heusel, Ramsauer, Unterthiner
  et~al.}]{heusel2017gans}
Heusel, M.; Ramsauer, H.; Unterthiner, T.; et~al. 2017.
\newblock Gans trained by a two time-scale update rule converge to a local nash
  equilibrium.
\newblock \emph{Advances in neural information processing systems}, 30.

\bibitem[{Hu et~al.(2024)Hu, Zhang, Zhang et~al.}]{hu2024gaussianavatar}
Hu, L.; Zhang, H.; Zhang, Y.; et~al. 2024.
\newblock Gaussianavatar: Towards realistic human avatar modeling from a single
  video via animatable 3d gaussians.
\newblock In \emph{CVPR}, 634--644.

\bibitem[{Hu, Hu, and Liu(2024)}]{hu2024gauhuman}
Hu, S.; Hu, T.; and Liu, Z. 2024.
\newblock Gauhuman: Articulated gaussian splatting from monocular human videos.
\newblock In \emph{CVPR}, 20418--20431.

\bibitem[{Huang et~al.(2023)Huang, Yi, Liu et~al.}]{huang2023one}
Huang, Y.; Yi, H.; Liu, W.; et~al. 2023.
\newblock One-shot implicit animatable avatars with model-based priors.
\newblock In \emph{ICCV}, 8974--8985.

\bibitem[{I{\c{s}}{\i}k et~al.(2023)I{\c{s}}{\i}k, R{\"u}nz, Georgopoulos
  et~al.}]{icsik2023humanrf}
I{\c{s}}{\i}k, M.; R{\"u}nz, M.; Georgopoulos, M.; et~al. 2023.
\newblock Humanrf: High-fidelity neural radiance fields for humans in motion.
\newblock \emph{ACM transactions on graphics (TOG)}, 42(4): 1--12.

\bibitem[{Jiang et~al.(2023)Jiang, Chen, Song et~al.}]{jiang2023instantavatar}
Jiang, T.; Chen, X.; Song, J.; et~al. 2023.
\newblock Instantavatar: Learning avatars from monocular video in 60 seconds.
\newblock In \emph{CVPR}, 16922--16932.

\bibitem[{Jiang et~al.(2022)Jiang, Yi, Samei et~al.}]{jiang2022neuman}
Jiang, W.; Yi, K.~M.; Samei, G.; et~al. 2022.
\newblock Neuman: Neural human radiance field from a single video.
\newblock In \emph{ECCV}, 402--418. Springer.

\bibitem[{Jiang et~al.(2025)Jiang, Liao, Li et~al.}]{jiang2025uv}
Jiang, Y.; Liao, Q.; Li, X.; et~al. 2025.
\newblock Uv gaussians: Joint learning of mesh deformation and gaussian
  textures for human avatar modeling.
\newblock \emph{Knowledge-Based Systems}, 320: 113470.

\bibitem[{Junkawitsch et~al.(2025)Junkawitsch, Sun, Zhu
  et~al.}]{junkawitsch2025eva}
Junkawitsch, H.; Sun, G.; Zhu, H.; et~al. 2025.
\newblock Eva: Expressive virtual avatars from multi-view videos.
\newblock In \emph{SIGGRAPH}, 1--11.

\bibitem[{Kerbl et~al.(2023)Kerbl, Kopanas, Leimk{\"u}hler
  et~al.}]{kerbl20233d}
Kerbl, B.; Kopanas, G.; Leimk{\"u}hler, T.; et~al. 2023.
\newblock 3d gaussian splatting for real-time radiance field rendering.
\newblock \emph{ACM Trans. Graph.}, 42(4): 139--1.

\bibitem[{Kim et~al.(2022)Kim, Nam, Kim et~al.}]{kim2022laplacianfusion}
Kim, H.; Nam, H.; Kim, J.; et~al. 2022.
\newblock Laplacianfusion: Detailed 3d clothed-human body reconstruction.
\newblock \emph{ACM Transactions on Graphics (TOG)}, 41(6): 1--14.

\bibitem[{Kim, Wee, and Xu(2024)}]{kim2024motion}
Kim, J.; Wee, D.; and Xu, D. 2024.
\newblock Motion-oriented compositional neural radiance fields for monocular
  dynamic human modeling.
\newblock In \emph{ECCV}, 476--493. Springer.

\bibitem[{Kocabas et~al.(2024)Kocabas, Chang, Gabriel et~al.}]{kocabas2024hugs}
Kocabas, M.; Chang, J.-H.~R.; Gabriel, J.; et~al. 2024.
\newblock Hugs: Human gaussian splats.
\newblock In \emph{CVPR}, 505--515.

\bibitem[{Lee et~al.(2025)Lee, Kang, Buehler et~al.}]{lee2025surfhead}
Lee, J.; Kang, T.; Buehler, M.; et~al. 2025.
\newblock Surfhead: Affine rig blending for geometrically accurate 2d gaussian
  surfel head avatars.
\newblock In \emph{ICLR}, volume 2025, 7735--7759.

\bibitem[{Lei et~al.(2024)Lei, Wang, Pavlakos et~al.}]{lei2024gart}
Lei, J.; Wang, Y.; Pavlakos, G.; et~al. 2024.
\newblock Gart: Gaussian articulated template models.
\newblock In \emph{CVPR}, 19876--19887.

\bibitem[{Li et~al.(2022)Li, Tanke, Vo et~al.}]{li2022tava}
Li, R.; Tanke, J.; Vo, M.; et~al. 2022.
\newblock Tava: Template-free animatable volumetric actors.
\newblock In \emph{ECCV}, 419--436. Springer.

\bibitem[{Li et~al.(2023)Li, Zheng, Liu et~al.}]{li2023posevocab}
Li, Z.; Zheng, Z.; Liu, Y.; et~al. 2023.
\newblock Posevocab: Learning joint-structured pose embeddings for human avatar
  modeling.
\newblock In \emph{SIGGRAPH}, 1--11.

\bibitem[{Li et~al.(2024)Li, Zheng, Wang et~al.}]{li2024animatable}
Li, Z.; Zheng, Z.; Wang, L.; et~al. 2024.
\newblock Animatable gaussians: Learning pose-dependent gaussian maps for
  high-fidelity human avatar modeling.
\newblock In \emph{CVPR}, 19711--19722.

\bibitem[{Lin et~al.(2022)Lin, Zhang, Zheng et~al.}]{lin2022learning}
Lin, S.; Zhang, H.; Zheng, Z.; et~al. 2022.
\newblock Learning implicit templates for point-based clothed human modeling.
\newblock In \emph{ECCV}, 210--228. Springer.

\bibitem[{Loper et~al.(2023)Loper, Mahmood, Romero, Pons-Moll, and
  Black}]{loper2023smpl}
Loper, M.; Mahmood, N.; Romero, J.; Pons-Moll, G.; and Black, M.~J. 2023.
\newblock SMPL: A skinned multi-person linear model.
\newblock In \emph{Seminal Graphics Papers: Pushing the Boundaries, Volume 2},
  851--866.

\bibitem[{Mildenhall et~al.(2021)Mildenhall, Srinivasan, Tancik
  et~al.}]{mildenhall2021nerf}
Mildenhall, B.; Srinivasan, P.~P.; Tancik, M.; et~al. 2021.
\newblock Nerf: Representing scenes as neural radiance fields for view
  synthesis.
\newblock \emph{Communications of the ACM}, 65(1): 99--106.

\bibitem[{Pang et~al.(2024)Pang, Zhu, Kortylewski et~al.}]{pang2024ash}
Pang, H.; Zhu, H.; Kortylewski, A.; et~al. 2024.
\newblock Ash: Animatable gaussian splats for efficient and photoreal human
  rendering.
\newblock In \emph{CVPR}, 1165--1175.

\bibitem[{Pavlakos et~al.(2019)Pavlakos, Choutas, Ghorbani
  et~al.}]{pavlakos2019expressive}
Pavlakos, G.; Choutas, V.; Ghorbani, N.; et~al. 2019.
\newblock Expressive body capture: 3d hands, face, and body from a single
  image.
\newblock In \emph{CVPR}, 10975--10985.

\bibitem[{Peng et~al.(2021{\natexlab{a}})Peng, Dong, Wang
  et~al.}]{peng2021animatable}
Peng, S.; Dong, J.; Wang, Q.; et~al. 2021{\natexlab{a}}.
\newblock Animatable neural radiance fields for modeling dynamic human bodies.
\newblock In \emph{ICCV}, 14314--14323.

\bibitem[{Peng et~al.(2021{\natexlab{b}})Peng, Zhang, Xu
  et~al.}]{peng2021neural}
Peng, S.; Zhang, Y.; Xu, Y.; et~al. 2021{\natexlab{b}}.
\newblock Neural body: Implicit neural representations with structured latent
  codes for novel view synthesis of dynamic humans.
\newblock In \emph{CVPR}, 9054--9063.

\bibitem[{Qian et~al.(2024)Qian, Wang, Mihajlovic et~al.}]{qian20243dgs}
Qian, Z.; Wang, S.; Mihajlovic, M.; et~al. 2024.
\newblock 3dgs-avatar: Animatable avatars via deformable 3d gaussian splatting.
\newblock In \emph{CVPR}, 5020--5030.

\bibitem[{Saito et~al.(2019)Saito, Huang, Natsume et~al.}]{saito2019pifu}
Saito, S.; Huang, Z.; Natsume, R.; et~al. 2019.
\newblock Pifu: Pixel-aligned implicit function for high-resolution clothed
  human digitization.
\newblock In \emph{ICCV}, 2304--2314.

\bibitem[{Saito et~al.(2024)Saito, Schwartz, Simon
  et~al.}]{saito2024relightable}
Saito, S.; Schwartz, G.; Simon, T.; et~al. 2024.
\newblock Relightable gaussian codec avatars.
\newblock In \emph{CVPR}, 130--141.

\bibitem[{Santesteban, Otaduy, and Casas(2022)}]{santesteban2022snug}
Santesteban, I.; Otaduy, M.~A.; and Casas, D. 2022.
\newblock Snug: Self-supervised neural dynamic garments.
\newblock In \emph{CVPR}, 8140--8150.

\bibitem[{Seth et~al.(2025)Seth, Dabral, Luvizon et~al.}]{seth2025pocoloco}
Seth, S.; Dabral, R.; Luvizon, D.~C.; et~al. 2025.
\newblock Pocoloco: A point cloud diffusion model of human shape in loose
  clothing.
\newblock In \emph{WACV}, 5197--5206.

\bibitem[{Shao et~al.(2025)Shao, Wang, Tian et~al.}]{shao2025degas}
Shao, Z.; Wang, D.; Tian, Q.-Y.; et~al. 2025.
\newblock Degas: Detailed expressions on full-body gaussian avatars.
\newblock In \emph{3DV}, 1529--1540. IEEE.

\bibitem[{Shao et~al.(2024)Shao, Wang, Li et~al.}]{shao2024splattingavatar}
Shao, Z.; Wang, Z.; Li, Z.; et~al. 2024.
\newblock Splattingavatar: Realistic real-time human avatars with mesh-embedded
  gaussian splatting.
\newblock In \emph{CVPR}, 1606--1616.

\bibitem[{Wang et~al.(2023{\natexlab{a}})Wang, Kang, Cao
  et~al.}]{wang2023neural}
Wang, C.; Kang, D.; Cao, Y.-P.; et~al. 2023{\natexlab{a}}.
\newblock Neural point-based volumetric avatar: Surface-guided neural points
  for efficient and photorealistic volumetric head avatar.
\newblock In \emph{SIGGRAPH Asia}, 1--12.

\bibitem[{Wang et~al.(2023{\natexlab{b}})Wang, Zhao, Sun
  et~al.}]{wang2023styleavatar}
Wang, L.; Zhao, X.; Sun, J.; et~al. 2023{\natexlab{b}}.
\newblock Styleavatar: Real-time photo-realistic portrait avatar from a single
  video.
\newblock In \emph{SIGGRAPH}, 1--10.

\bibitem[{Wang et~al.(2021)Wang, Mihajlovic, Ma et~al.}]{wang2021metaavatar}
Wang, S.; Mihajlovic, M.; Ma, Q.; et~al. 2021.
\newblock Metaavatar: Learning animatable clothed human models from few depth
  images.
\newblock \emph{Advances in Neural Information Processing Systems}, 34:
  2810--2822.

\bibitem[{Wang et~al.(2004)Wang, Bovik, Sheikh et~al.}]{wang2004image}
Wang, Z.; Bovik, A.~C.; Sheikh, H.~R.; et~al. 2004.
\newblock Image quality assessment: from error visibility to structural
  similarity.
\newblock \emph{IEEE transactions on image processing}, 13(4): 600--612.

\bibitem[{Wen et~al.(2024)Wen, Zhao, Ren et~al.}]{wen2024gomavatar}
Wen, J.; Zhao, X.; Ren, Z.; et~al. 2024.
\newblock Gomavatar: Efficient animatable human modeling from monocular video
  using gaussians-on-mesh.
\newblock In \emph{CVPR}, 2059--2069.

\bibitem[{Weng et~al.(2022)Weng, Curless, Srinivasan
  et~al.}]{weng2022humannerf}
Weng, C.-Y.; Curless, B.; Srinivasan, P.~P.; et~al. 2022.
\newblock Humannerf: Free-viewpoint rendering of moving people from monocular
  video.
\newblock In \emph{CVPR}, 16210--16220.

\bibitem[{Wu et~al.(2024)Wu, Yi, Fang et~al.}]{wu20244d}
Wu, G.; Yi, T.; Fang, J.; et~al. 2024.
\newblock 4d gaussian splatting for real-time dynamic scene rendering.
\newblock In \emph{CVPR}, 20310--20320.

\bibitem[{Xiang et~al.(2022)Xiang, Bagautdinov, Stuyck
  et~al.}]{xiang2022dressing}
Xiang, D.; Bagautdinov, T.; Stuyck, T.; et~al. 2022.
\newblock Dressing avatars: Deep photorealistic appearance for physically
  simulated clothing.
\newblock \emph{ACM Transactions on Graphics (TOG)}, 41(6): 1--15.

\bibitem[{Xiang et~al.(2021)Xiang, Prada, Bagautdinov
  et~al.}]{xiang2021modeling}
Xiang, D.; Prada, F.; Bagautdinov, T.; et~al. 2021.
\newblock Modeling clothing as a separate layer for an animatable human avatar.
\newblock \emph{ACM Transactions on Graphics (TOG)}, 40(6): 1--15.

\bibitem[{Xiao et~al.(2024)Xiao, Zhang, Xu et~al.}]{xiao2024neca}
Xiao, J.; Zhang, Q.; Xu, Z.; et~al. 2024.
\newblock NECA: Neural customizable human avatar.
\newblock In \emph{CVPR}, 20091--20101.

\bibitem[{Xu et~al.(2024)Xu, Chen, Li et~al.}]{xu2024gaussian}
Xu, Y.; Chen, B.; Li, Z.; et~al. 2024.
\newblock Gaussian head avatar: Ultra high-fidelity head avatar via dynamic
  gaussians.
\newblock In \emph{CVPR}, 1931--1941.

\bibitem[{Yang et~al.(2026)Yang, Kukreja, Pinkus et~al.}]{yang2026sam}
Yang, X.; Kukreja, D.; Pinkus, D.; et~al. 2026.
\newblock Sam 3d body: Robust full-body human mesh recovery.
\newblock In \emph{CVPR}, 7209--7219.

\bibitem[{Yang et~al.(2024)Yang, Gao, Zhou et~al.}]{yang2024deformable}
Yang, Z.; Gao, X.; Zhou, W.; et~al. 2024.
\newblock Deformable 3d gaussians for high-fidelity monocular dynamic scene
  reconstruction.
\newblock In \emph{CVPR}, 20331--20341.

\bibitem[{Ye et~al.(2025)Ye, Ma, Ci et~al.}]{ye2025freecloth}
Ye, H.; Ma, X.; Ci, H.; et~al. 2025.
\newblock FreeCloth: Free-form Generation Enhances Challenging Clothed Human
  Modeling.
\newblock In \emph{CVPR}, 15987--15997.

\bibitem[{Yu et~al.(2023)Yu, Cheng, Liu et~al.}]{yu2023monohuman}
Yu, Z.; Cheng, W.; Liu, X.; et~al. 2023.
\newblock Monohuman: Animatable human neural field from monocular video.
\newblock In \emph{CVPR}, 16943--16953.

\bibitem[{Zhan et~al.(2025)Zhan, Shao, Yang et~al.}]{zhan2025real}
Zhan, Y.; Shao, T.; Yang, Y.; et~al. 2025.
\newblock Real-time high-fidelity Gaussian human avatars with position-based
  interpolation of spatially distributed MLPs.
\newblock In \emph{CVPR}, 26297--26307.

\bibitem[{Zhang et~al.(2025)Zhang, Liu, Lin et~al.}]{zhang2025guava}
Zhang, D.; Liu, Y.; Lin, L.; et~al. 2025.
\newblock Guava: Generalizable upper body 3d gaussian avatar.
\newblock In \emph{ICCV}, 14205--14217.

\bibitem[{Zhang et~al.(2018)Zhang, Isola, Efros et~al.}]{zhang2018unreasonable}
Zhang, R.; Isola, P.; Efros, A.~A.; et~al. 2018.
\newblock The unreasonable effectiveness of deep features as a perceptual
  metric.
\newblock In \emph{CVPR}, 586--595.

\bibitem[{Zheng et~al.(2023{\natexlab{a}})Zheng, Yifan, Wetzstein
  et~al.}]{zheng2023pointavatar}
Zheng, Y.; Yifan, W.; Wetzstein, G.; et~al. 2023{\natexlab{a}}.
\newblock Pointavatar: Deformable point-based head avatars from videos.
\newblock In \emph{CVPR}, 21057--21067.

\bibitem[{Zheng et~al.(2024)Zheng, Zhao, Yang et~al.}]{zheng2024physavatar}
Zheng, Y.; Zhao, Q.; Yang, G.; et~al. 2024.
\newblock Physavatar: Learning the physics of dressed 3d avatars from visual
  observations.
\newblock In \emph{ECCV}, 262--284. Springer.

\bibitem[{Zheng et~al.(2022)Zheng, Huang, Yu et~al.}]{zheng2022structured}
Zheng, Z.; Huang, H.; Yu, T.; et~al. 2022.
\newblock Structured local radiance fields for human avatar modeling.
\newblock In \emph{CVPR}, 15893--15903.

\bibitem[{Zheng et~al.(2023{\natexlab{b}})Zheng, Zhao, Zhang
  et~al.}]{zheng2023avatarrex}
Zheng, Z.; Zhao, X.; Zhang, H.; et~al. 2023{\natexlab{b}}.
\newblock Avatarrex: Real-time expressive full-body avatars.
\newblock \emph{ACM Transactions on Graphics (TOG)}, 42(4): 1--19.

\bibitem[{Zhou et~al.(2024)Zhou, Peng, Xu et~al.}]{zhou2024animatable}
Zhou, X.; Peng, S.; Xu, Z.; et~al. 2024.
\newblock Animatable implicit neural representations for creating realistic
  avatars from videos.
\newblock \emph{IEEE Transactions on Pattern Analysis and Machine
  Intelligence}, 46(6): 4147--4159.

\bibitem[{Zhou et~al.(2019)Zhou, Barnes, Lu et~al.}]{zhou2019continuity}
Zhou, Y.; Barnes, C.; Lu, J.; et~al. 2019.
\newblock On the continuity of rotation representations in neural networks.
\newblock In \emph{CVPR}, 5745--5753.

\bibitem[{Zielonka et~al.(2025)Zielonka, Bagautdinov, Saito
  et~al.}]{zielonka2025drivable}
Zielonka, W.; Bagautdinov, T.; Saito, S.; et~al. 2025.
\newblock Drivable 3d gaussian avatars.
\newblock In \emph{3DV}, 979--990. IEEE.

\end{thebibliography}

\clearpage
\appendix

\section{Appendix A: Theoretical Proofs}
\label{app:proofs}

\subsection{Proof of Proposition~1}

\begin{proposition}[Characterization of the Rotation Prior]
\label{prop:procrustes}
Let $F \in \mathbb{R}^{3\times 3}$ and let
\[
\begin{aligned}
F &= U \Sigma V^\top,\qquad \Sigma = \operatorname{diag}(\sigma_1,\sigma_2,\sigma_3),\\
&\sigma_1\ge \sigma_2 \ge \sigma_3 \ge 0.
\end{aligned}
\]
Define
\[
D=\operatorname{diag}\!\bigl(1,\,1,\,\det(UV^\top)\bigr),
\qquad
R_\star:=UDV^\top.
\]
Then $R_\star\in SO(3)$ and
\[
R_\star \in \arg\min_{R\in SO(3)} \|F-R\|_F^2.
\]
If, in addition, $F$ is full-rank and $\det(UV^\top)=1$, then
\[
R_\star = UV^\top = F(F^\top F)^{-1/2}.
\]
\end{proposition}

\begin{proof}
For any $R \in SO(3)$, orthogonal invariance of the Frobenius norm gives
\[
\|F-R\|_F^2
=
\|U^\top(F-R)V\|_F^2
=
\|\Sigma-U^\top R V\|_F^2.
\]
Set $Q:=U^\top R V$. Since $U$, $V$, and $R$ are orthogonal, $Q$ is orthogonal, and
\[
\det(Q)=\det(U^\top)\det(R)\det(V)=\det(UV^\top),
\]
because $\det(R)=1$ and $\det(U^\top)=\det(U)$ for orthogonal $U$. Therefore
\[
\begin{aligned}
\|F-R\|_F^2
&=
\|\Sigma-Q\|_F^2 \\
&=
\|\Sigma\|_F^2+\|Q\|_F^2-2\,\mathrm{tr}(\Sigma Q) \\
&=
\|\Sigma\|_F^2+3-2\,\mathrm{tr}(\Sigma Q).
\end{aligned}
\]
Thus minimizing $\|F-R\|_F^2$ over $R\in SO(3)$ is equivalent to
\[
\max_{Q\in O(3),\ \det(Q)=d} \mathrm{tr}(\Sigma Q),
\qquad
d:=\det(UV^\top)\in\{\pm1\}.
\]
Write $Q=[q_{ij}]_{i,j=1}^3$. Since each row of an orthogonal matrix has unit norm, $|q_{ii}|\le 1$ for all $i$, so
\[
\mathrm{tr}(\Sigma Q)=\sigma_1 q_{11}+\sigma_2 q_{22}+\sigma_3 q_{33}.
\]
If $d=1$, choosing $Q=I$ yields $\mathrm{tr}(\Sigma Q)=\sigma_1+\sigma_2+\sigma_3$, which is maximal because $q_{ii}\le 1$ and $\sigma_i\ge 0$.
If $d=-1$, then $Q$ must contain an odd number of sign reversals; to maximize the weighted sum, the negative sign is placed on the smallest singular value, giving
\[
\mathrm{tr}(\Sigma Q)\le \sigma_1+\sigma_2-\sigma_3,
\]
attained by $Q=\operatorname{diag}(1,1,-1)$.
In both cases, a maximizer is $Q_\star = D=\operatorname{diag}(1,1,d)$, yielding $R_\star = UDV^\top$.
Since
\[
\begin{aligned}
\det(R_\star) &= \det(U)\det(D)\det(V^\top) \\
&= \det(UV^\top)\det(D) = d^2 = 1,
\end{aligned}
\]
and $R_\star$ is orthogonal as a product of orthogonal matrices, we have $R_\star\in SO(3)$.

Finally, if $F$ is full-rank and $\det(UV^\top)=1$, then $D=I$ and $R_\star=UV^\top$. From $F=U\Sigma V^\top$, we have $F^\top F = V\Sigma^2V^\top$ and $(F^\top F)^{-1/2}=V\Sigma^{-1}V^\top$, where $\Sigma^{-1}$ exists since $F$ is full-rank. Hence
\[
F(F^\top F)^{-1/2}
=
U\Sigma V^\top V\Sigma^{-1}V^\top
=
UV^\top
=
R_\star.
\]
\end{proof}

\subsection{Proof of Proposition~2}

\begin{proposition}[Singular-Value Bound for the Approximate Deformation Gradient]
\label{prop:sv_bound}
Let $F = \sum_{j=1}^J w_j R_j$, where $R_j \in SO(3)$, $w_j \ge 0$, and $\sum_{j=1}^J w_j = 1$. Then $\|F\|_2 \le 1$, and consequently all singular values satisfy
\[
0 \le \sigma_i(F) \le 1,\qquad i=1,2,3.
\]
If $F$ is full-rank, then $0 < \sigma_i(F) \le 1$ for $i=1,2,3$.
\end{proposition}

\begin{proof}
For any $x \in \mathbb{R}^3$, using the triangle inequality and Euclidean-norm preservation of each $R_j \in SO(3)$,
\[
\begin{aligned}
\|Fx\|_2
&= \left\|\sum_{j=1}^J w_j R_j x\right\|_2
\le \sum_{j=1}^J w_j \|R_j x\|_2 \\
&= \sum_{j=1}^J w_j \|x\|_2
= \|x\|_2.
\end{aligned}
\]
Thus $\sigma_1(F)=\|F\|_2 = \sup_{x\neq 0}\|Fx\|_2/\|x\|_2 \le 1$. Because singular values are nonnegative and ordered as $\sigma_1(F)\ge \sigma_2(F)\ge \sigma_3(F)\ge 0$, we obtain $0 \le \sigma_i(F)\le 1$ for $i=1,2,3$. If $F$ is full-rank, none of its singular values vanish, so $0 < \sigma_i(F)\le 1$.
\end{proof}

\subsection{Proposition~3: Closed-Form Compression Strength for Coaxial Rotational Blends}

\begin{proposition}[Compression Strength for Coaxial Rotational Blends]
\label{prop:wrinkle_strength}
Let $F=\sum_{j=1}^J w_j R_{\mathbf u}(\theta_j)$, where $R_{\mathbf u}(\theta_j)\in SO(3)$ denotes a rotation by angle $\theta_j$ about a common unit axis $\mathbf u$, with $w_j\ge 0$ and $\sum_{j=1}^J w_j=1$. Define
\[
z:=\sum_{j=1}^J w_j e^{i\theta_j},
\qquad
\rho:=|z|\le 1.
\]
Then the singular values of $F$ satisfy $\sigma_1(F)=1$ and $\sigma_2(F)=\sigma_3(F)=\rho$. Therefore, the scalar compression intensity induced by the smallest singular value is
\[
1-\sigma_3(F)=1-\rho=1-\left|\sum_{j=1}^J w_j e^{i\theta_j}\right|.
\]
\end{proposition}

\begin{proof}
Let $Q\in SO(3)$ be any rotation whose third column is $\mathbf u$. In the coordinate system aligned with $\mathbf u$,
\[
Q^\top F Q
=
\sum_{j=1}^J w_j Q^\top R_{\mathbf u}(\theta_j) Q
=
\begin{pmatrix}
a & -b & 0\\
b & a & 0\\
0 & 0 & 1
\end{pmatrix},
\]
where $a=\sum_{j=1}^J w_j\cos\theta_j$ and $b=\sum_{j=1}^J w_j\sin\theta_j$. Denote the upper-left $2\times 2$ block by $B=\bigl(\begin{smallmatrix}a & -b\\ b & a\end{smallmatrix}\bigr)$, with $\rho=\sqrt{a^2+b^2}=|\sum_{j=1}^J w_j e^{i\theta_j}|$. If $\rho>0$, then $\rho^{-1}B\in SO(2)$, so both singular values of $B$ equal $\rho$; if $\rho=0$, then $B=0$ and both singular values again equal $\rho$. The remaining singular value of $Q^\top FQ$ is $1$ along $\mathbf u$. By orthogonal invariance of singular values and $\rho\le 1$, $\sigma_1(F)=1$ and $\sigma_2(F)=\sigma_3(F)=\rho$, giving $1-\sigma_3(F)=1-\rho$.
\end{proof}

\noindent\textbf{Remark.}
In the coaxial case above, $\sigma_2(F)=\sigma_3(F)$, so the maximally compressed direction is not unique: any unit vector orthogonal to $\mathbf u$ is a valid right singular vector when $\rho<1$. Thus the scalar compression strength $a_\omega$ is the primary well-defined quantity under degeneracy, while the vector component acts as an auxiliary cue; in practice, non-coaxial neighboring influences and spatially varying skinning weights break this degeneracy.

\subsection{Proposition~4: Rest-Pose Correctness of the Prior Frame}

\begin{proposition}[Rest-Pose Correctness of the Prior Frame]
\label{prop:rest_pose}
When all joint rotations are identity ($R_j = I$ for all $j$), one has $R_{\mathrm{prior}} = R_{\mathrm{SLF}}$. Hence the third axis of the prior frame aligns exactly with the canonical surface normal.
\end{proposition}

\begin{proof}
At rest pose, $F=\sum_j w_j I = I$ since $\sum_j w_j=1$. Writing the SVD as $I=I\cdot I\cdot I^\top$ gives $R_{\mathrm{rot}}=I$ from Eq.~\eqref{eq:proper_rotation_projection}, so Eq.~\eqref{eq:rotation_prior} yields $R_{\mathrm{prior}} = R_{\mathrm{rot}}R_{\mathrm{SLF}} = R_{\mathrm{SLF}} = [\mathbf e_t \mid \mathbf e_b \mid \mathbf e_n]$, whose third column is the canonical surface normal $\mathbf e_n$.
\end{proof}

\subsection{Proposition~5: Detached Prior Evaluation}

\begin{proposition}[Detached Prior Evaluation]
\label{prop:decoupling}
Let $\theta_{\mathrm{pos}}$ denote the parameters of the position prediction network, and let $\bar{\mathbf{x}}=\operatorname{sg}(\mathbf{x})$ be the stop-gradient query point used to evaluate the geometry-derived priors. Assume $\{w_j(\bar{\mathbf{x}})\}$, $R_{\mathrm{SLF}}(\bar{\mathbf{x}})$, and $F(\bar{\mathbf{x}})=\sum_j w_j(\bar{\mathbf{x}})\,R_j$ are evaluated from detached quantities, while $\{R_j\}$ come directly from the input skeleton state independently of $\theta_{\mathrm{pos}}$. Let $\boldsymbol{\sigma}$, $R_{\mathrm{rot}}$, and $\boldsymbol{\omega}$ denote the outputs of the SVD/projection routines applied to $F(\bar{\mathbf{x}})$. Then
\[
\frac{\partial R_{\mathrm{prior}}}{\partial \theta_{\mathrm{pos}}}\equiv 0,
\qquad
\frac{\partial \boldsymbol{\sigma}}{\partial \theta_{\mathrm{pos}}}\equiv 0,
\qquad
\frac{\partial \boldsymbol{\omega}}{\partial \theta_{\mathrm{pos}}}\equiv 0.
\]
\end{proposition}

\begin{proof}
By definition of stop-gradient, $\partial\bar{\mathbf{x}}/\partial\theta_{\mathrm{pos}}\equiv 0$. Consequently $\partial w_j(\bar{\mathbf{x}})/\partial\theta_{\mathrm{pos}}\equiv 0$ and $\partial R_{\mathrm{SLF}}(\bar{\mathbf{x}})/\partial\theta_{\mathrm{pos}}\equiv 0$. Since $\{R_j\}$ depend only on the input skeleton state, $\partial F(\bar{\mathbf{x}})/\partial\theta_{\mathrm{pos}}\equiv 0$. Applying deterministic SVD and projection routines to $F(\bar{\mathbf{x}})$ therefore yields $\partial\boldsymbol{\sigma}/\partial\theta_{\mathrm{pos}}\equiv 0$, $\partial R_{\mathrm{rot}}/\partial\theta_{\mathrm{pos}}\equiv 0$, and $\partial\boldsymbol{\omega}/\partial\theta_{\mathrm{pos}}\equiv 0$ without requiring SVD differentiability at repeated singular values. Finally, $R_{\mathrm{prior}} = R_{\mathrm{rot}} R_{\mathrm{SLF}}(\bar{\mathbf{x}})$ is a product of two detached factors with respect to $\theta_{\mathrm{pos}}$, so $\partial R_{\mathrm{prior}}/\partial\theta_{\mathrm{pos}}\equiv 0$.
\end{proof}

\section{Appendix B: Evaluation Protocols and Cross-Dataset Details}
\label{app:protocols}

\paragraph{Dataset splits and OOD definition.}
All avatars are subject-specific and trained on synchronized multi-view RGB videos from selected camera views over a contiguous training frame segment, with remaining frames and camera views held out for evaluation. For the controlled Actor01 comparison experiments (Appendices~C--D), training uses frames 48--1749 across 46 camera views, validation uses frames 1750--1849, and testing evaluates 327 held-out frames (1850--2176) on two cameras (training camera 4 and completely held-out camera 126, totaling 654 targets), sharing the subject's canonical template and rig across matched runs. Supplementary diagnostic and sensitivity experiments labeled 600K in Appendices~C--D use a matched 600K-iteration training budget under identical optimization settings within each comparison, whereas main-model evaluations use the 800K models. Cross-identity driving animates a trained avatar using another subject's pose sequence, and cross-dataset motion transfer (e.g., driving ActorsHQ subjects with AMASS or AvatarReX sequences, or in-the-wild monocular videos) constitutes our out-of-distribution (OOD) driving setting.

\paragraph{Per-subject cross-dataset breakdown.}
Table~\ref{tab:app_cross_subject} reports per-subject metrics underlying the THUman4.0 and AvatarReX columns of Table~\ref{tab:comparison} (500 images per subject, 2,000 total). FID is computed per subject-camera group (250 images per group) using \texttt{pytorch-fid} (2048D Inception features on GT bounding-box crops padded by 50\,px on white background and resized to $512{\times}512$), averaged across cameras, subjects, and datasets.

\begin{table}[t]
\centering
\setlength{\tabcolsep}{2.2pt}
\small
\begin{tabular}{@{}llcccc@{}}
\toprule
Dataset & Subject & H-PSNR$\uparrow$ & SSIM$\uparrow$ & LPIPS$\downarrow$ & FID$\downarrow$ \\
\midrule
THUman4.0 & subject01 & 26.49 & 0.9793 & 0.0381 & 25.01 \\
THUman4.0 & subject02 & 24.66 & 0.9801 & 0.0423 & 29.25 \\
\textit{THUman4.0} & \textit{mean (2)} & \textit{25.58} & \textit{0.9797} & \textit{0.0402} & \textit{27.13} \\
\midrule
AvatarReX & lbn2 & 27.59 & 0.9728 & 0.0295 & 19.40 \\
AvatarReX & zzr & 28.14 & 0.9793 & 0.0302 & 19.13 \\
\textit{AvatarReX} & \textit{mean (2)} & \textit{27.87} & \textit{0.9760} & \textit{0.0299} & \textit{19.27} \\
\midrule
\textbf{Overall} & \textbf{mean (4)} & \textbf{26.72} & \textbf{0.9779} & \textbf{0.0350} & \textbf{23.20} \\
\bottomrule
\end{tabular}
\caption{\textbf{Per-Subject Cross-Dataset Reconstruction Results for PUG.} Each subject is evaluated on 500 images (2,000 total); overall mean equally weights the two datasets.}
\label{tab:app_cross_subject}
\end{table}

\paragraph{Regional (ROI) reconstruction on THUman4.0 and AvatarReX.}
To examine local fidelity in articulation-dense regions, Table~\ref{tab:app_e1_roi} breaks down PUG's reconstruction quality over MHR-projected anatomical ROIs (head/face, hands, and body/clothing proxy) across the same 2,000 images (3,710 valid hand observations after excluding occluded/tiny hands). Regional SSIM and LPIPS use common white-masked crops (256\,px LPIPS) and are therefore not directly comparable to full-image 512\,px LPIPS.

\begin{table}[t]
\centering
\setlength{\tabcolsep}{2.8pt}
\small
\begin{tabular}{@{}llccc@{}}
\toprule
Dataset & Region & H-PSNR$\uparrow$ & SSIM$\uparrow$ & LPIPS$\downarrow$ \\
\midrule
THUman4.0 & Head / Face & 28.02 & 0.9460 & 0.0631 \\
THUman4.0 & Hands & 22.70 & 0.8969 & 0.0745 \\
THUman4.0 & Body / Clothing & 26.24 & 0.9503 & 0.0142 \\
\midrule
AvatarReX & Head / Face & 31.15 & 0.9563 & 0.0402 \\
AvatarReX & Hands & 25.08 & 0.9232 & 0.0609 \\
AvatarReX & Body / Clothing & 28.15 & 0.9615 & 0.0119 \\
\midrule
Mean & Head / Face & 29.59 & 0.9511 & 0.0516 \\
Mean & Hands & 23.89 & 0.9100 & 0.0677 \\
Mean & Body / Clothing & 27.20 & 0.9559 & 0.0130 \\
\bottomrule
\end{tabular}
\caption{\textbf{Regional (ROI) Reconstruction Metrics for PUG.} Evaluated over projected anatomical masks on THUman4.0 and AvatarReX.}
\label{tab:app_e1_roi}
\end{table}

\section{Appendix C: Controlled Geometric Prior Analyses}
\label{app:controlled_priors}

\paragraph{Regional breakdown: PUG vs.\ direct covariance transport.}
Table~\ref{tab:app_e3_roi} compares PUG against direct covariance transport ($FCF^\top$) under matched 600K training on the 654 held-out Actor01 targets across shared anatomical ROIs. Both arms retain the same backbone, SLF anchor, conditioning inputs, residual capacity, initialization, and supervision; only the anisotropy parameterization changes. PUG delivers a clear +0.507\,dB gain and better SSIM/LPIPS in the head/face region, whereas hands and body/clothing exhibit mixed metric rankings.

\begin{table}[t]
\centering
\setlength{\tabcolsep}{2.0pt}
\small
\begin{tabular}{@{}llcccc@{}}
\toprule
Region & Method & Obs. & H-PSNR$\uparrow$ & SSIM$\uparrow$ & LPIPS$\downarrow$ \\
\midrule
Global & Full (PUG) & 654 & \textbf{20.977} & \textbf{0.9321} & 0.0618 \\
Global & Transport & 654 & 20.950 & 0.9311 & \textbf{0.0616} \\
\midrule
Head/Face & Full (PUG) & 654 & \textbf{22.576} & \textbf{0.8650} & \textbf{0.0907} \\
Head/Face & Transport & 654 & 22.069 & 0.8474 & 0.0967 \\
\midrule
Hands & Full (PUG) & 1292 & 20.004 & \textbf{0.8994} & \textbf{0.0605} \\
Hands & Transport & 1292 & \textbf{20.108} & 0.8981 & 0.0614 \\
\midrule
Body/Cloth & Full (PUG) & 654 & 21.264 & \textbf{0.8947} & 0.0359 \\
Body/Cloth & Transport & 654 & \textbf{21.309} & 0.8914 & \textbf{0.0358} \\
\bottomrule
\end{tabular}
\caption{\textbf{Regional Comparison: PUG vs.\ Direct Covariance Transport (600K).} Evaluated on identical 654 held-out Actor01 targets with shared anatomical masks (256\,px ROI LPIPS).}
\label{tab:app_e3_roi}
\end{table}

\paragraph{Canonical and posed anisotropy diagnostics.}
Table~\ref{tab:app_anisotropy} reports anisotropy statistics over the 327 held-out Actor01 poses under both canonical (pre-LBS scale condition number $\kappa=s_{\max}/s_{\min}$ and local-$z$ vs.\ canonical normal, 158,731 anchors) and posed covariance (eigenvalue condition number $\kappa=\sqrt{\lambda_{\max}/\lambda_{\min}}$ and shortest covariance axis vs.\ LBS-deformed surface normal, 149,894 interior UV anchors) definitions. Relative to direct transport, Full (PUG) reduces mean $\kappa$ and extreme high-$\kappa$ misalignment under both definitions (canonical 0.05\% vs.\ 0.08\%; posed 6.78\% vs.\ 7.57\%), while direct transport achieves higher mean alignment and lower mean score, reflecting a trade-off between average alignment and extreme tail misalignment. On the continuous weight field, surrogate $F$ consistently lowers mean $\kappa$, mean score, and extreme misalignment compared to $J_T$ (canonical 0.08\% vs.\ 0.25\%; posed 5.65\% vs.\ 10.06\%).

\begin{table}[!tb]
\centering
\setlength{\tabcolsep}{1.8pt}
\small
\begin{tabular}{@{}l ccccc@{}}
\toprule
Variant (600K) & $\kappa\downarrow$ & $\log\kappa\downarrow$ & Align.$\uparrow$ & Score$\downarrow$ & Extreme$\downarrow$ \\
\midrule
\multicolumn{6}{@{}l}{\textbf{Canonical Anisotropy} \textit{(158,731 anchors)}} \\
\multicolumn{6}{@{}l}{\textit{Native cached weights}} \\
Full (PUG) & \textbf{79.68} & \textbf{2.60} & 0.8588 & 0.228 & \textbf{0.05\%} \\
Direct cov.\ transport & 143.57 & 3.41 & \textbf{0.9507} & \textbf{0.155} & 0.08\% \\
\multicolumn{6}{@{}l}{\textit{Shared continuous weight field}} \\
Surrogate $F$ (PUG) & \textbf{51.71} & \textbf{2.52} & \textbf{0.8542} & \textbf{0.243} & \textbf{0.08\%} \\
Full Jacobian $J_T$ & 290.99 & 3.03 & 0.8355 & 0.320 & 0.25\% \\
\midrule
\multicolumn{6}{@{}l}{\textbf{Posed Covariance Anisotropy} \textit{(149,894 interior anchors)}} \\
\multicolumn{6}{@{}l}{\textit{Native cached weights}} \\
Full (PUG) & \textbf{84.19} & \textbf{2.65} & 0.6689 & 0.949 & \textbf{6.78\%} \\
Direct cov.\ transport & 173.70 & 3.44 & \textbf{0.7644} & \textbf{0.894} & 7.57\% \\
\multicolumn{6}{@{}l}{\textit{Shared continuous weight field}} \\
Surrogate $F$ (PUG) & \textbf{53.75} & \textbf{2.56} & 0.6876 & \textbf{0.846} & \textbf{5.65\%} \\
Full Jacobian $J_T$ & 310.26 & 3.09 & \textbf{0.6903} & 1.071 & 10.06\% \\
\bottomrule
\end{tabular}
\caption{\textbf{Canonical and Posed Anisotropy Diagnostics Across Controlled 600K Comparisons.} Mean $\kappa$, mean $\log\kappa$, alignment, score $\log(\kappa)(1-\mathrm{align})$, and extreme fraction ($\kappa>100$, alignment $<0.5$).}
\label{tab:app_anisotropy}
\end{table}

\section{Appendix D: Robustness and Failure Analysis}
\label{app:robustness}

\paragraph{Temporal training density.}
Table~\ref{tab:app_sparse} evaluates retaining one out of every three training frames on Actor01 (1,702 $\rightarrow$ 568 frames) under identical 600K updates, initialization, and shared template/rig assets. Subsampling training observations reduces H-PSNR by only 0.262\,dB and SSIM by 0.0014, indicating graceful degradation with sparser temporal image supervision.

\begin{table}[t]
\centering
\setlength{\tabcolsep}{2.8pt}
\small
\begin{tabular}{@{}lcccc@{}}
\toprule
Setting (600K) & Frames & H-PSNR$\uparrow$ & SSIM$\uparrow$ & LPIPS$\downarrow$ \\
\midrule
Full frames & 1,702 & 20.977 & 0.9321 & 0.0618 \\
1-in-3 sparse & 568 & 20.715 & 0.9307 & 0.0626 \\
$\Delta$ (Sparse $-$ Full) & $-$66.6\% & $-$0.262 & $-$0.0014 & +0.0008 \\
\bottomrule
\end{tabular}
\caption{\textbf{Temporal Density Sensitivity on Actor01 (600K).} Evaluated on 654 held-out targets with shared canonical template and rig.}
\label{tab:app_sparse}
\end{table}

\paragraph{Sensitivity to pose estimation noise.}
To quantify sensitivity to inaccurate poses, Table~\ref{tab:app_noise} injects fixed-amplitude, independently signed local hinge perturbations ($0^\circ, 1^\circ, 3^\circ, 5^\circ$, averaged over 3 random sign trials across 24 Actor01 targets) into either 4 elbow/knee joints or 32 finger hinge joints while recomputing all pose-dependent skeleton states, UV maps, priors, and skinning transforms. Small ($1^\circ$) elbow/knee noise causes mild degradation ($-$0.54\,dB), whereas larger ($3^\circ$--$5^\circ$) body-joint errors noticeably misalign the avatar ($-$3.30 to $-$5.35\,dB); finger perturbations produce smaller full-image changes because hands occupy a small fraction of pixels.

\begin{table}[t]
\centering
\setlength{\tabcolsep}{3.2pt}
\small
\begin{tabular}{@{}lcccc@{}}
\toprule
Perturbed Joints & Noise & H-PSNR$\uparrow$ & SSIM$\uparrow$ & LPIPS$\downarrow$ \\
\midrule
Elbows \& knees (4) & $0^\circ$ & 27.92 & 0.9666 & 0.0325 \\
Elbows \& knees (4) & $1^\circ$ & 27.38 & 0.9653 & 0.0330 \\
Elbows \& knees (4) & $3^\circ$ & 24.62 & 0.9586 & 0.0362 \\
Elbows \& knees (4) & $5^\circ$ & 22.57 & 0.9530 & 0.0402 \\
\midrule
Finger hinges (32) & $1^\circ$ & 27.91 & 0.9666 & 0.0325 \\
Finger hinges (32) & $3^\circ$ & 27.80 & 0.9663 & 0.0327 \\
Finger hinges (32) & $5^\circ$ & 27.60 & 0.9659 & 0.0329 \\
\bottomrule
\end{tabular}
\caption{\textbf{Pose Noise Sensitivity.} Fixed-amplitude local hinge perturbations averaged over 3 random sign trials on 24 Actor01 targets, with all pose-dependent inputs recomputed.}
\label{tab:app_noise}
\end{table}

\paragraph{Challenging garments on DNA-Rendering.}
We further evaluate PUG on DNA-Rendering~\cite{cheng2023dnarendering} subject \texttt{0012\_09} (wearing a patterned long-sleeve shirt; 600K training on frames 0--119 across 14 views, holding out frames 135--149 and cameras 24/44). Table~\ref{tab:app_dna} shows strong reconstruction on seen poses and views (26.82\,dB) and solid novel-view synthesis (22.26\,dB), while large unseen bending lowers H-PSNR to 18.81/17.83\,dB, exhibiting blurred shirt patterns and local sleeve/hand boundary errors where cloth deformation departs from training poses.

\begin{table}[t]
\centering
\setlength{\tabcolsep}{2.4pt}
\small
\begin{tabular}{@{}lcccc@{}}
\toprule
Regime (0012\_09) & Imgs & H-PSNR$\uparrow$ & SSIM$\uparrow$ & LPIPS$\downarrow$ \\
\midrule
Seen pose / Seen view & 30 & 26.82 & 0.9909 & 0.0224 \\
Seen pose / Novel view & 60 & 22.26 & 0.9816 & 0.0402 \\
Novel pose / Seen view & 15 & 18.81 & 0.9713 & 0.0417 \\
Novel pose / Novel view & 30 & 17.83 & 0.9641 & 0.0677 \\
\bottomrule
\end{tabular}
\caption{\textbf{DNA-Rendering Evaluation (Subject 0012\_09, 600K).} Patterned long-sleeve subject evaluated across four pose/view holdout regimes (135 targets total).}
\label{tab:app_dna}
\end{table}

\section{Appendix E: Diagnostic Definitions and Additional Visualizations}
\label{app:visuals}

\paragraph{Driven-pose diagnostic metrics.}
For Figure~\ref{fig:e1_diagnostics}, we evaluate the test-time driving path on 500 held-out Actor01 frames and measure canonical Gaussian attributes before LBS transport: offset magnitude $\|\mathbf{x}_n-\mathbf{x}^{0}_n\|_2$, scale condition number $\kappa=s_{\max}/s_{\min}$, surface-normal alignment $\mathrm{align}=|\mathbf{e}_{z,n}^{\top}\hat{\mathbf{n}}_n|$ (where $\mathbf{e}_{z,n}$ is the local $z$ axis of the predicted Gaussian rotation and $\hat{\mathbf{n}}_n$ is the canonical surface normal), and the non-geometric anisotropy score $\log(\kappa)(1-\mathrm{align})$, which is high for strongly anisotropic Gaussians poorly aligned with the canonical surface frame.

\begin{figure*}[t]
\centering
\includegraphics[width=0.92\textwidth]{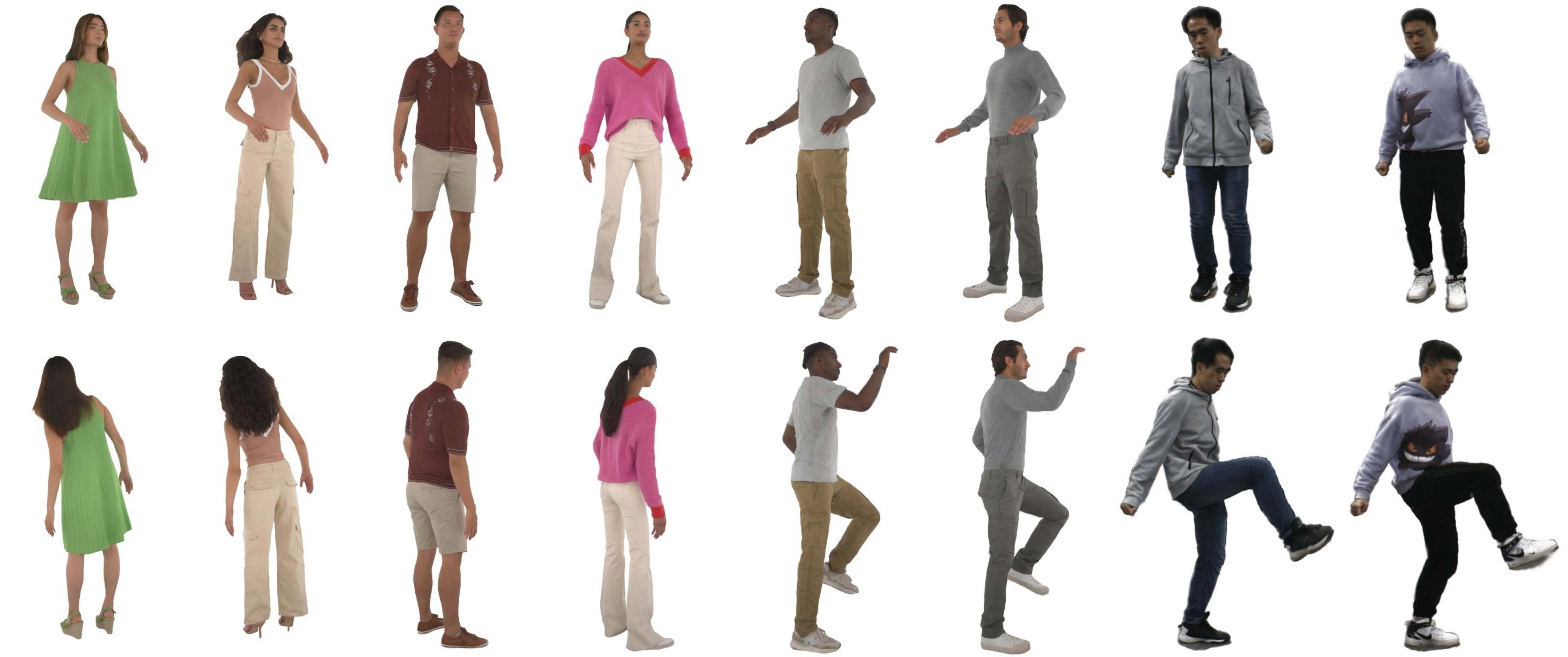}
\caption{\textbf{Qualitative Results.} Novel-view renderings of our full model across diverse poses, faithfully reconstructing clothing wrinkles, hand articulation, and natural body deformations under large motion.}
\label{fig:supp_qualitive}
\end{figure*}

\begin{figure*}[t]
\centering
\includegraphics[width=0.98\textwidth]{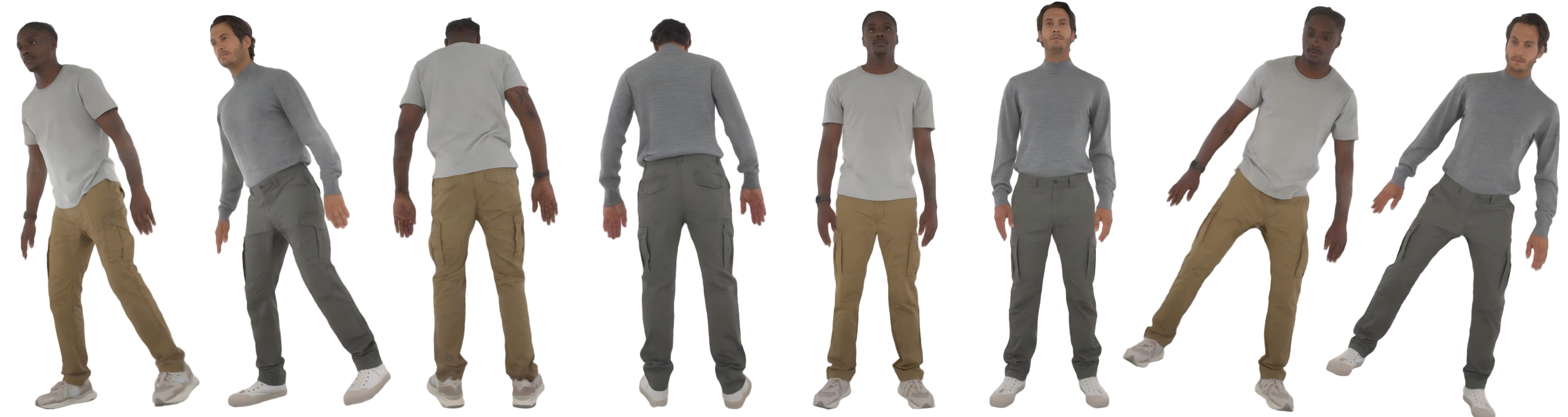}
\caption{\textbf{Additional Qualitative Results.} Novel-view renderings of two ActorsHQ subjects under diverse poses, showing faithful appearance and geometry.}
\label{fig:supp_additional_qualitative}
\end{figure*}

\begin{figure*}[t]
\centering
\includegraphics[width=0.88\textwidth]{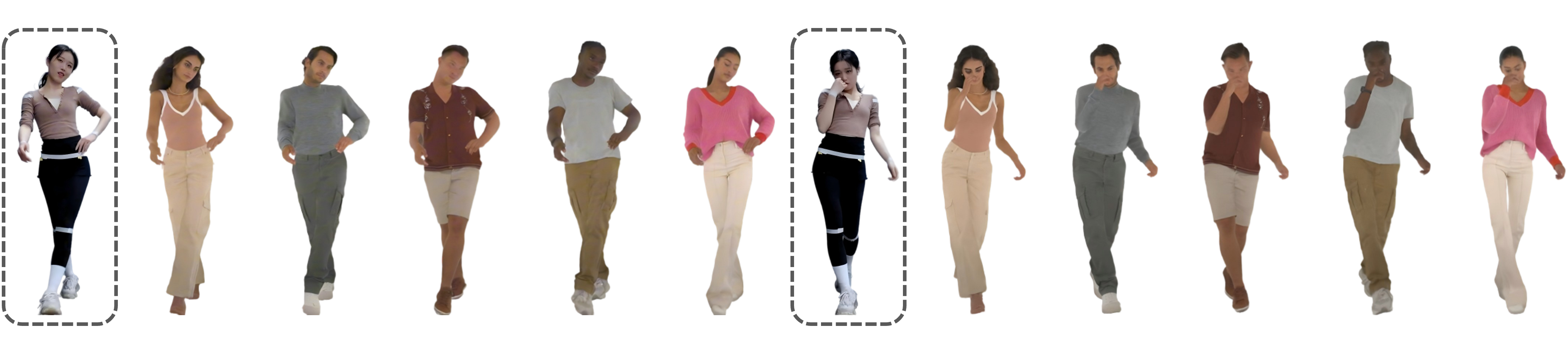}
\caption{\textbf{Additional Monocular-Driven Animation.} Avatars driven by monocular video (dashed boxes) across different identities.}
\label{fig:supp_mono_additional}
\end{figure*}

\begin{figure*}[t]
\centering
\includegraphics[width=0.98\textwidth]{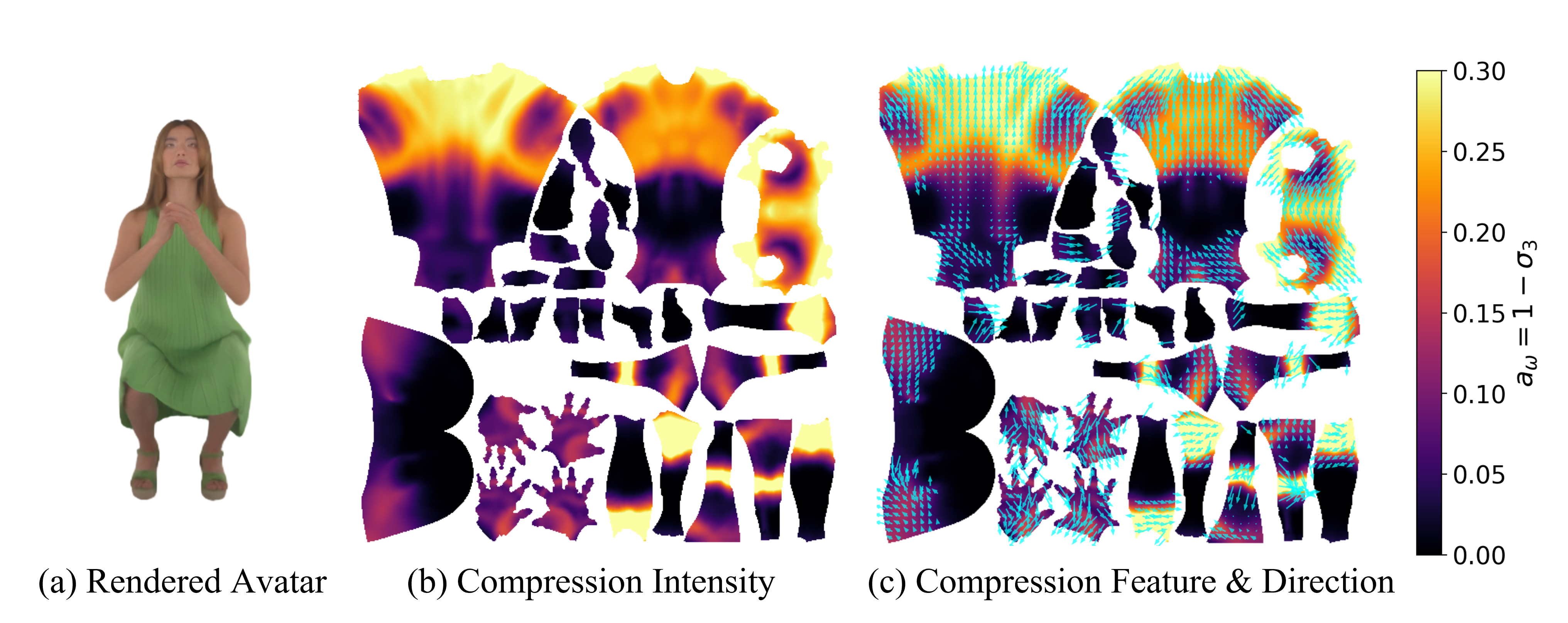}
\caption{\textbf{Deformation Prior Visualization.} (a)~Rendered avatar in a posed frame. (b)~Per-Gaussian compression intensity $a_\omega = 1 - \sigma_3$ mapped onto canonical UV space; warmer colors indicate stronger local compression induced by blended joint rotations. (c)~Compression direction field $\widetilde{\mathbf{v}}_3$ (cyan quivers) overlaid on the $a_\omega$ heatmap, showing spatial coherence orthogonal to joint rotation axes.}
\label{fig:supp_sigma_compression_orientation}
\end{figure*}

\begin{figure*}[t]
\centering
\includegraphics[width=0.98\textwidth]{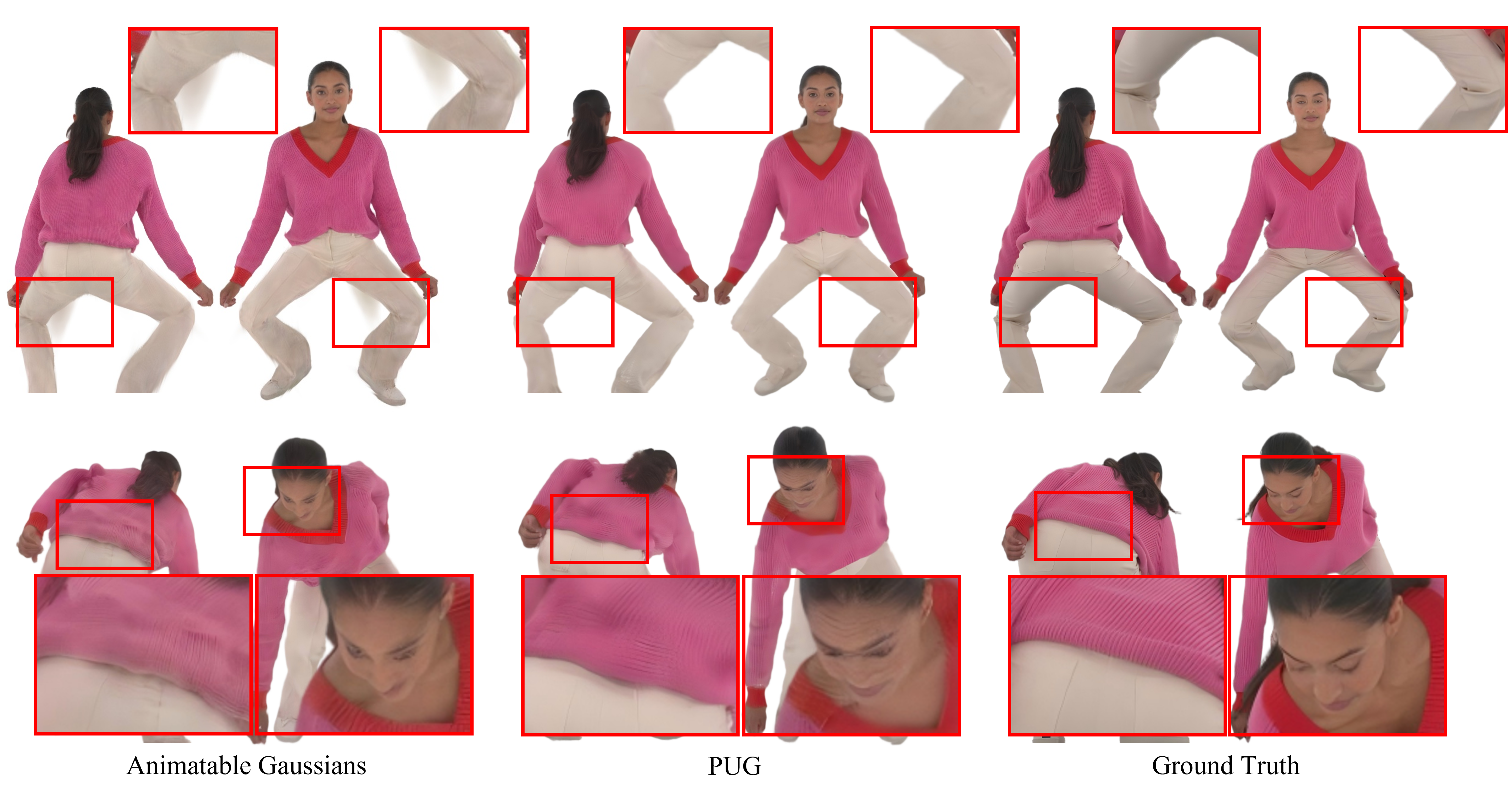}
\caption{\textbf{Comparison with Animatable Gaussians on Unseen Test Poses.} Two unseen test poses of an additional subject rendered by Animatable Gaussians (left), PUG (center), and ground truth (right), with close-up insets on clothing folds and facial regions.}
\label{fig:supp_subject04_compare}
\end{figure*}

\begin{figure*}[t]
\centering
\includegraphics[width=0.98\textwidth]{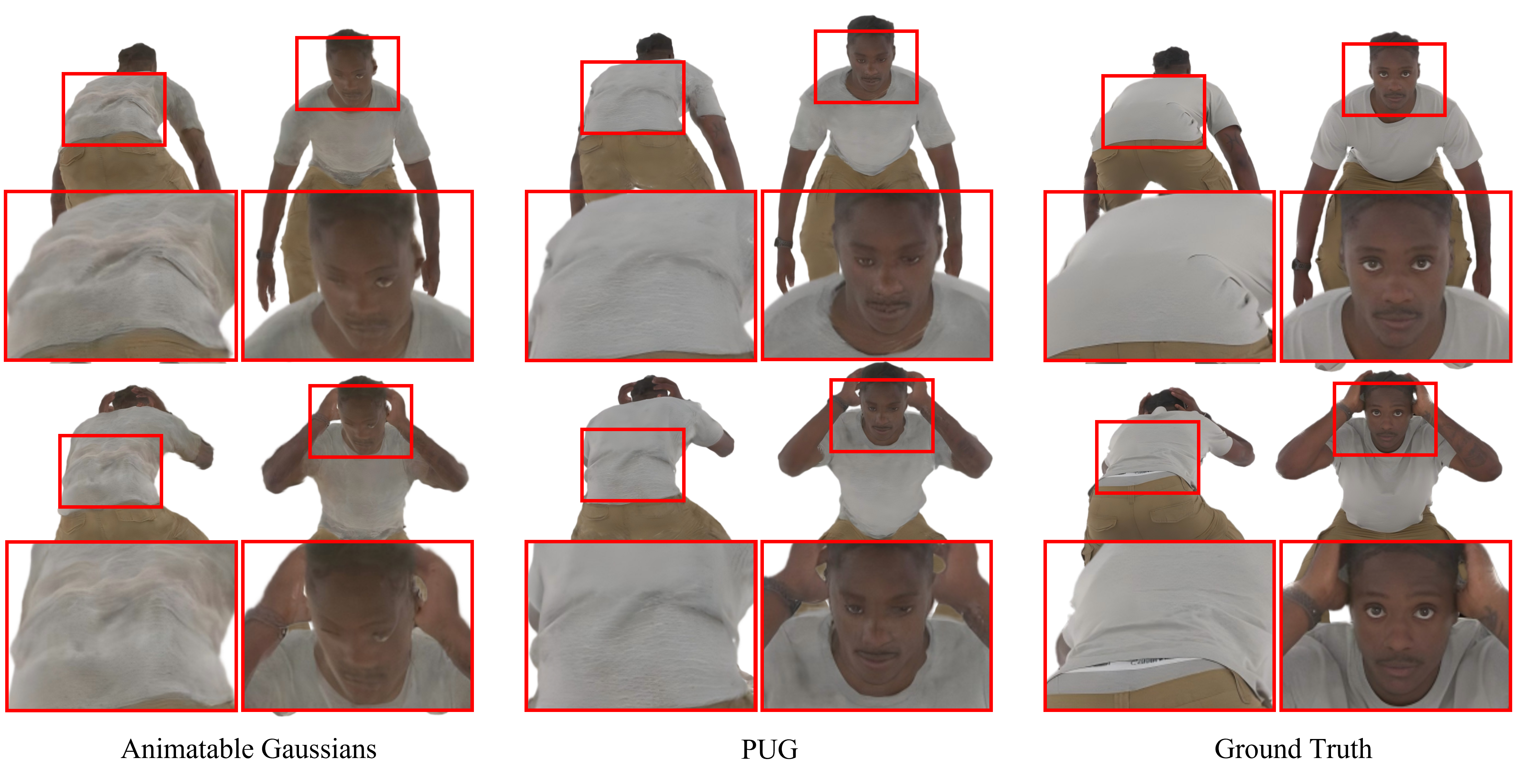}
\caption{\textbf{Comparison with Animatable Gaussians on Unseen Test Poses.} Two unseen test poses of another subject rendered by Animatable Gaussians (left), PUG (center), and ground truth (right), showing sharper wrinkle structures and more coherent facial details under unseen large articulation.}
\label{fig:supp_subject_compare}
\end{figure*}

\begin{figure*}[t]
\centering
\includegraphics[width=0.98\textwidth]{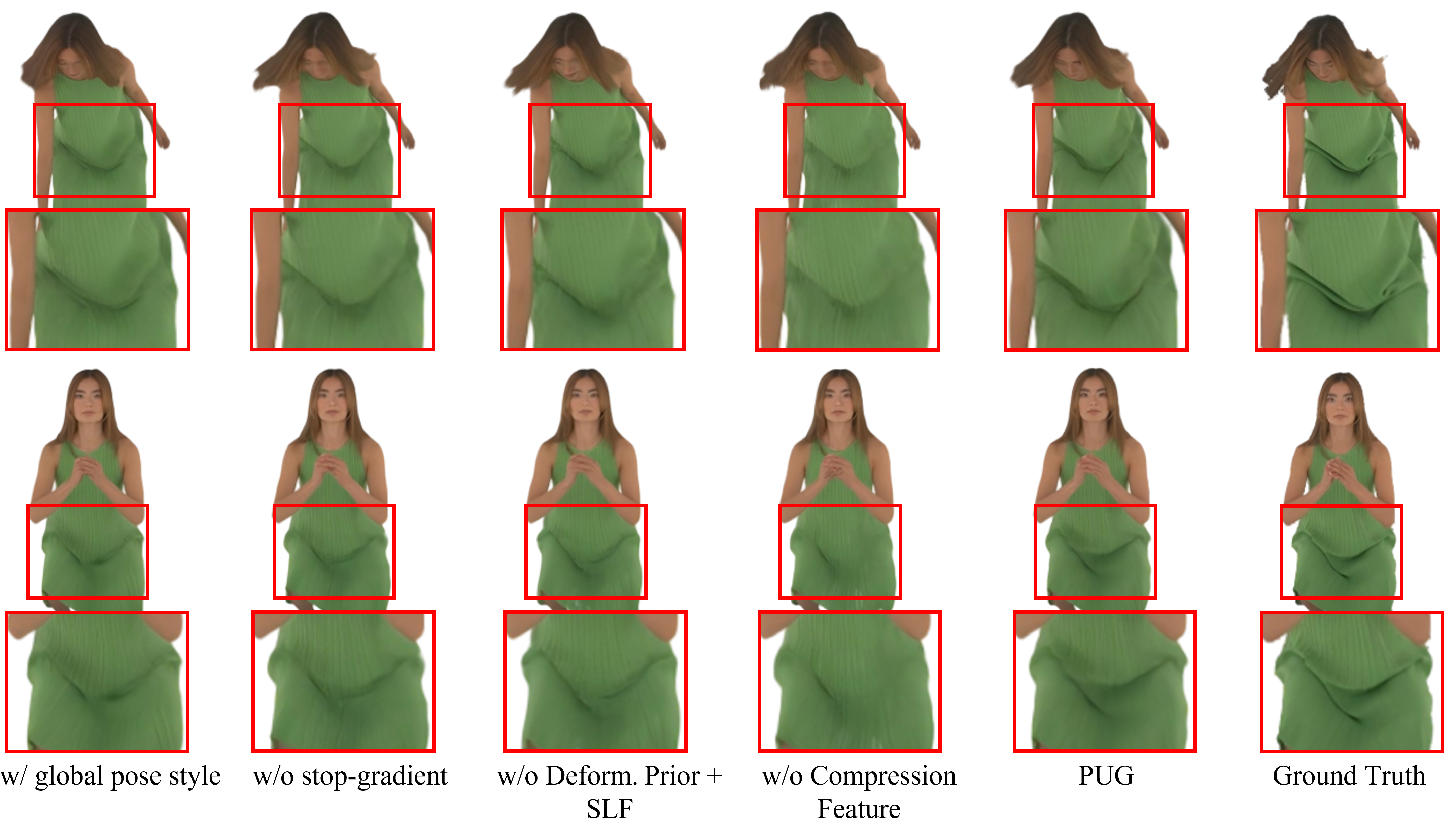}
\caption{\textbf{Ablation Visualization.} Removing the compression feature $\boldsymbol{\omega}$ notably degrades wrinkle fidelity; the full model best preserves clothing geometry.}
\label{fig:supp_ablation_vis}
\end{figure*}

\paragraph{Additional visual comparisons and prior visualizations.}
Figures~\ref{fig:supp_qualitive} and~\ref{fig:supp_additional_qualitative} show additional novel-view renderings across diverse poses. Figure~\ref{fig:supp_mono_additional} presents additional monocular-video-driven identities using SAM 3D BODY~\cite{yang2026sam}. Figure~\ref{fig:supp_sigma_compression_orientation} visualizes the compression intensity $a_\omega$ and direction field $\widetilde{\mathbf{v}}_3$ in canonical UV space, confirming that compression concentrates at articulated regions and aligns orthogonally to joint rotation axes. Figures~\ref{fig:supp_subject04_compare} and~\ref{fig:supp_subject_compare} provide unseen-pose comparisons against Animatable Gaussians, and Figure~\ref{fig:supp_ablation_vis} illustrates the visual effect of removing the compression feature $\boldsymbol{\omega}$.

\end{document}